\documentclass[10pt,twocolumn,letterpaper]{article}

\usepackage[pagenumbers]{cvpr} 

\definecolor{cvprblue}{rgb}{0.21,0.49,0.74}
\usepackage[pagebackref,breaklinks,colorlinks,allcolors=cvprblue]{hyperref}
\usepackage{booktabs}
\usepackage{multirow}
\usepackage{lipsum}
\usepackage{tabularx}
\usepackage[table]{xcolor}
\usepackage{adjustbox}
\usepackage{pifont}
\definecolor{r}{RGB}{255,185,185}
\definecolor{o}{RGB}{255,210,150}
\definecolor{y}{RGB}{255,248,200}

\def\confName{CVPR}
\def\confYear{2027}

\title{MoLaW: Motion-Aligned Laplace-Pole Memory with Wavelet Refinement for All-in-One Video Restoration}

\author{
    Zhuodong Jiang,\enspace Zinuo You,\enspace Alin Achim,\enspace Nantheera Anantrasirichai\\
    University of Bristol\\
    Bristol, United Kingdom\\
    {\tt\small
    \{zhuodong.jiang,zinuo.you,Alin.Achim,N.Anantrasirichai\}@bristol.ac.uk}
}

\begin{document}
\maketitle
\begin{abstract} 
All-in-one video restoration must exploit complementary information across frames under unknown, compound, and time-varying degradations while limiting the propagation of corrupted or misaligned features. We propose \textbf{MoLaW}, a latent dynamical framework that couples motion-aligned latent states with a wavelet-domain reconstruction readout. These states accumulate input-derived information across frames and serve as temporal memory. A forced transport-reaction formulation motivates their input-driven local dynamics along motion trajectories. Globally learned stable complex Laplace poles parameterize the reaction dynamics, enabling closed-form state updates with distinct retention timescales and damped oscillatory responses. Content- and alignment-conditioned gates regulate state updates and readout. Frame- and subband-conditioned pole mixing aggregates representations of this memory. The resulting state readouts are fused with local wavelet features to predict spatially localized residual corrections across scales and orientations. Besides, we augment paired rain, snow, haze, and low-light videos with time-varying synthetic degradations. On this dataset, MoLaW improves low-light PSNR by 3.54 dB and reduces overall warping error by 26.9\% over the strongest evaluated all-in-one video restoration baseline. It achieves competitive restoration quality on real-world videos from VideoLQ and OceanXplore. Ablations and controlled comparisons support the benefits of motion-aligned pole-based dynamics and wavelet refinement. The code is available at \url{https://github.com/theflash987/MoLaW}.
\end{abstract}    
\section{Introduction}
\label{sec:intro}
Existing video restoration methods~\cite{chan2021basicvsr,chan2022basicvsr++,liu2022learning,liang2024vrt,liang2022recurrent,li2023simple} demonstrate strong performance under task-specific degradation settings. In practice, however, degradation types and strengths may be unknown, coexist, and vary over time as motion and capture conditions change~\cite{zhao2024avernet}. These problems hence motivate all-in-one video restoration (AVR), which seeks to handle diverse degradations within a single shared model. In this setting, exploiting complementary observations across frames without propagating corrupted or misaligned information remains a central challenge. Recently, AVR methods adapt alignment and reconstruction through degradation conditioning~\cite{zhao2024avernet,zhao2026favernet} and mitigate corruption interference through selective propagation~\cite{zhao2025lavernet}. Similarly, historical feature retrieval~\cite{ghasemabadi2024learning} and state-space modeling with frequency-adaptive fusion~\cite{lu2025aim} provide further mechanisms for exploiting this information. These approaches supplement current-frame features with temporal evidence that can facilitate reconstructing details obscured in individual frames. A natural way to retain this is through a recurrent latent state that accumulates input-derived information across frames, which we refer to as temporal memory.

\begin{figure}[!t]
    \centering
    \includegraphics[width=\linewidth]{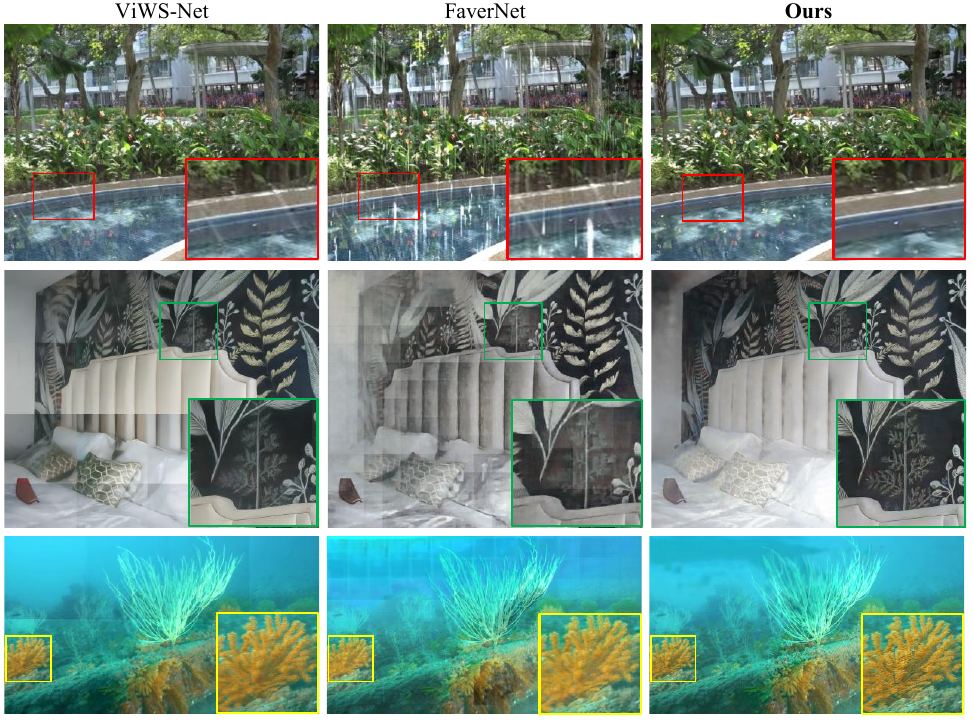}
    \caption{
        Visual comparisons of state-of-the-art methods, ViWS-Net~\cite{yang2023video} and FaverNet~\cite{zhao2026favernet}. \textbf{Top}: rain scenes, \textbf{middle}: haze scenes from our constructed dataset, and \textbf{bottom}: real-world OceanXplore~\cite{wang2026oceanxl}. MoLaW offers clearer structures with fewer artifacts.
    }
    \label{fig:teaser}
\end{figure}

However, using such memory effectively requires selectively retaining reliable temporal information and adapting its readout to the spatial details being reconstructed. First, propagating corrupted observations can carry degradation artifacts into restored frames, while outdated or misaligned features can produce ghosting or temporally inconsistent textures~\cite{mao2025making,zhao2024avernet}. The memory updates and readout should therefore be conditioned on content and alignment reliability. Second, retained information must be adapted to local detail recovery. A historical observation might remain informative for a coarse contour while providing unreliable cues for fine texture affected by blur or residual misalignment~\cite{rao2024rethinking}. This motivates conditioning memory readout on the spatial detail component being restored, alongside controlling which information is retained.

To realize these, we propose Motion-Aligned Laplace-Pole Memory with Wavelet Refinement (\textbf{MoLaW}), an AVR framework that couples motion-aligned dynamical memory with wavelet-domain reconstruction. The latent state serves as temporal memory and evolves under a forced transport-reaction formulation, where the motion transports historical states along trajectories, local reaction dynamics govern their evolution, and current input features provide the forcing. Globally learned stable complex Laplace poles~\cite{gu2022parameterization} parameterize the reaction dynamics, providing the closed-form state updates without numerical ODE integration, while content- and alignment-conditioned gates regulate state updates and readout. For the detail reconstruction, wavelet decomposition of the degraded input and base restoration provide spatially localized subband features across scales and orientations. Frame- and subband-conditioned pole mixing then aggregates memory representations according to frame content, temporal characteristics, and local reconstruction cues. The resulting state readouts are fused with local subband features to predict residual corrections, adapting temporal information to each reconstruction component. \cref{fig:teaser} illustrates MoLaW's improved restoration quality on our constructed dataset and real-world videos.

To assess restoration under compound and time-varying degradations discussed previously, we construct a paired dataset from existing videos covering rain, snow, haze, and low-light conditions. Following the degradation operator set of AverNet~\cite{zhao2024avernet}, we augment inputs with noise, blur, and compression whose strengths vary smoothly over time. In this setting, MoLaW improves low-light PSNR by 3.54~dB and reduces overall warping error by 26.9\% over the best evaluated all-in-one video restoration baseline. Moreover, MoLaW achieves competitive restoration quality on real-world videos from VideoLQ~\cite{chan2022investigating} and underwater sequences from OceanXplore~\cite{wang2026oceanxl} without paired clean references. Ablations and controlled comparisons verify the contributions of motion-aligned Laplace-pole memory and memory-guided wavelet refinement. Our contributions are summarized as follows:
\begin{itemize}
    \item We present \textbf{motion-aligned Laplace-pole memory} inspired by a forced transport-reaction formulation for selective accumulation of temporal information.
    \item We design \textbf{wavelet-domain reconstruction} readout using frame- and subband-conditioned pole mixing to adapt temporal memory for detail refinement across scales and orientations.
    \item We conduct extensive experiments on paired and unpaired real-world videos, and construct a weather and low-light dataset with additional time-varying degradations.
\end{itemize}
\section{Related Work}
\noindent \textbf{All-in-One Video Restoration.} 
Video restoration exploits complementary information across frames through recurrent propagation~\cite{chan2021basicvsr,chan2022basicvsr++,zhu2022deep,zheng2022progressive} and Transformer-based temporal aggregation~\cite{liang2024vrt,liang2022recurrent,liu2022learning}. BasicVSR~\cite{chan2021basicvsr} adopts bidirectional flow-aligned propagation. BasicVSR++~\cite{chan2022basicvsr++} augments this framework with second-order propagation and deformable alignment. For attention-based temporal aggregation, VRT~\cite{liang2024vrt} combines clip-wise attention with parallel warping, whereas RVRT~\cite{liang2022recurrent} integrates parallel intra-clip processing with recurrent inter-clip propagation. AVR further addresses multiple unknown degradations within a shared model. ViWS-Net~\cite{yang2023video} learns weather-invariant features through adversarial learning, and CDUN~\cite{cheng2023cross} employs sequence-wise degradation estimates for conditional unfolding. In order to handle time-varying degradations, AverNet~\cite{zhao2024avernet} adopts prompt-guided alignment and enhancement. FaverNet~\cite{zhao2026favernet} instead guides restoration and alignment using degradation cues from the frequency domain. LaverNet~\cite{zhao2025lavernet} suppresses degradation interference through selective feature propagation. By combining coarse dehazing with temporal prompts, ORCANet~\cite{li2026all} addresses evolving compound weather degradations.

\vspace{1mm}\noindent \textbf{Temporal Memory and State-Space Modeling.}
Reusing temporal information requires motion correspondence and control over memory updates. For instance, TTVSR~\cite{liu2022learning} applies attention to tokens along aligned spatiotemporal trajectories, while TURTLE~\cite{ghasemabadi2024learning} pairs a frame history router with historical feature alignment. State-space models go beyond feature aggregation by describing temporal evolution through transitions between latent states. TS--Mamba~\cite{zhu2026trajectory} selects trajectory-aligned historical tokens and integrates them through shifted state-space blocks for online video super-resolution. S4D~\cite{gu2022parameterization} further investigates stable complex-valued modes and discretization schemes for diagonal state-space models, providing a structured formulation of temporal dynamics.

\begin{figure*}[htbp]
    \centering
    \includegraphics[width=\linewidth]{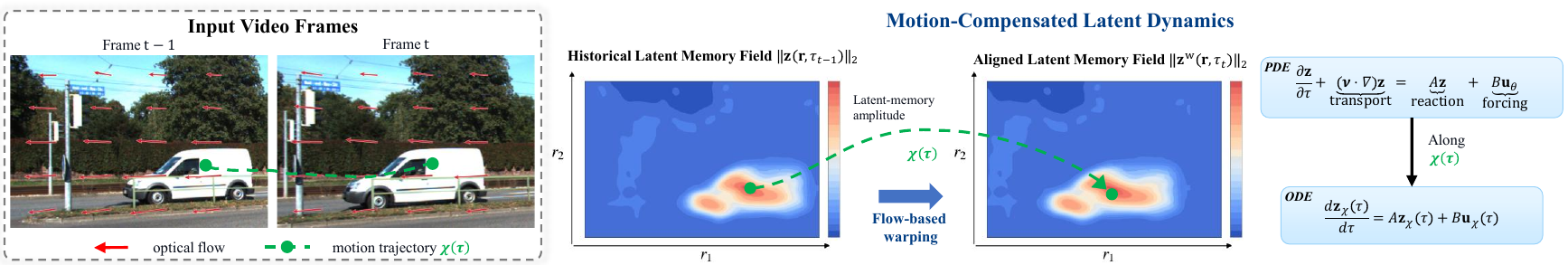}
    \caption{
    \textbf{Schematic of the motion-aligned latent-state (memory) dynamics.} Flow-based warping aligns historical memory with the current frame, yielding the warped history $\mathbf z^{\mathrm{w}}$. Along motion trajectories, the transport-reaction model reduces to a temporal ODE that evolves memory and incorporates current-frame features. The updated state then serves as history for the next propagation step.}
    \label{fig:framework}
\end{figure*}

\vspace{1mm}\noindent \textbf{Frequency- and Wavelet-Based Restoration.}
Frequency-aware processing enables selective recovery of structure and detail. AIM-VR~\cite{lu2025aim} combines dual-path Mamba modeling with frequency-adaptive fusion. At the representation level, wavelets decompose features into spatially localized subbands across scales and orientations. For temporal restoration, DSTNet~\cite{pan2023deep} propagates wavelet features through discriminative fusion for video deblurring. RCDM~\cite{viswanathan2025low} combines wavelet features, deformable alignment, and recurrent memory for video super-resolution. Alongside temporal fusion, VD-Diff~\cite{rao2024rethinking} incorporates diffusion-generated high-frequency priors into wavelet-aware video deblurring with bidirectional propagation. Wave-Mamba~\cite{zou2024wave} instead uses low-frequency state-space features to guide high-frequency detail refinement in low-light images.
\section{Preliminaries}
\label{sec:preliminaries}

\subsection{Problem Formulation}
Given a degraded video $\mathbf{X}=\{X_t\}_{t=1}^{T}$, AVR seeks its clean counterpart $\mathbf{Y}=\{Y_t\}_{t=1}^{T}$, where $X_t,Y_t\in\mathbb{R}^{3\times H\times W}$. We consider a sequence-level model $\mathbf{X}=\mathcal{D}(\mathbf{Y};\boldsymbol{\xi}), \hat{\mathbf{Y}}=\mathcal{F}_{\theta}(\mathbf{X})$, where $\hat{\mathbf{Y}}=\{\hat{Y}_t\}_{t=1}^{T}$ denotes predicted clean video, $\mathcal{F}_{\theta}$ is the restoration model, and $\boldsymbol{\xi}$ collects the unknown degradation conditions and stochastic perturbations. Operator $\mathcal{D}$ accommodates compound, time-varying degradations and inter-frame dependencies. 

The restoration model is trained towards
\begin{equation}
   \min_{\theta} \mathbb{E}_{(\mathbf{X},\mathbf{Y})\sim\mathcal{P}}[\mathcal{L}(\mathcal{F}_{\theta}(\mathbf{X}),\mathbf{Y})],
\end{equation}
where $\mathcal{P}$ is the paired training distribution, $\mathcal{L}$ is a restoration objective, and the detailed objective is given in \cref*{sec:supp_training_objective}.

\begin{table*}[t]
    \centering
    \caption{Quantitative comparison on the constructed test set. WE and tLPIPS are reported in $10^{-2}$ and $10^{-1}$, respectively. The parameter counts (Million) and inference time (ms/frame) are also included. Red/orange/yellow indicate $1^{\text{st}}$/$2^{\text{nd}}$/$3^{\text{rd}}$ place.}
    \label{tab:weather_comparison}

    \footnotesize
    \setlength{\tabcolsep}{3pt}

    \begin{adjustbox}{max width=\textwidth,center}
    \begin{tabular}{l|ccc|ccc|ccc|ccc|cc|cc}
        \toprule
        \multirow{2}{*}{Method}
        & \multicolumn{3}{c|}{Low-light}
        & \multicolumn{3}{c|}{Haze}
        & \multicolumn{3}{c|}{Rain}
        & \multicolumn{3}{c|}{Snow}
        & \multicolumn{2}{c|}{Temporal}
        & \multicolumn{2}{c}{Complexity} \\

        \cmidrule(lr){2-4}
        \cmidrule(lr){5-7}
        \cmidrule(lr){8-10}
        \cmidrule(lr){11-13}
        \cmidrule(lr){14-15}
        \cmidrule(lr){16-17}

        & PSNR$\uparrow$ & SSIM$\uparrow$ & LPIPS$\downarrow$
        & PSNR$\uparrow$ & SSIM$\uparrow$ & LPIPS$\downarrow$
        & PSNR$\uparrow$ & SSIM$\uparrow$ & LPIPS$\downarrow$
        & PSNR$\uparrow$ & SSIM$\uparrow$ & LPIPS$\downarrow$
        & WE$\downarrow$ & tLPIPS$\downarrow$
        & \#Param & Time$\downarrow$ \\
        \midrule

        WDiffusion~\cite{ozdenizci2023restoring}
        & 20.8588 & 0.8213 & 0.2365
        & 15.5752 & 0.7466 & 0.4563
        & 22.4040 & 0.7272 & 0.2305
        & 23.1300 & 0.8507 & \cellcolor{r}0.1440
        & 2.1514 & 1.0668 & 80.0 & 108972.0 \\

        TransWeather~\cite{valanarasu2022transweather}
        & 25.7213 & 0.8556 & 0.2122
        & \cellcolor{o}17.7715 & 0.8039 & \cellcolor{y}0.4095
        & 21.8315 & 0.7214 & 0.2595
        & 23.0292 & 0.8109 & 0.1807
        & 0.7925 & 0.5966 & 38.1 & 97.4 \\

        AirNet~\cite{li2022all}
        & 7.5487 & 0.3662 & 0.7311
        & 13.1519 & 0.6946 & 0.6234
        & 14.8251 & 0.4148 & 0.5395
        & 15.4391 & 0.5501 & 0.4340
        & 5.8105 & 1.7154 & 8.9 & 1388.7 \\

        PromptIR~\cite{potlapalli2023promptir}
        & \cellcolor{o}27.3411 & 0.8589 & 0.2625
        & 16.7405 & 0.7735 & 0.4607
        & 22.3179 & 0.7386 & 0.2881
        & 22.1887 & 0.8310 & 0.2407
        & 1.2450 & 0.8912 & 35.6 & 3196.8 \\

        \midrule

        BasicVSR++~\cite{chan2022basicvsr++}
        & 23.5761 & 0.8025 & 0.2673
        & 17.3750 & 0.7268 & 0.5339
        & \cellcolor{y}26.2790 & \cellcolor{y}0.8031 & \cellcolor{o}0.1957
        & \cellcolor{o}24.4291 & 0.8043 & 0.1926
        & \cellcolor{y}0.6540 & 0.3664 & 7.4 & 187.5 \\

        ShiftNet~\cite{li2023simple}
        & \cellcolor{y}26.0722 & \cellcolor{o}0.8962 & \cellcolor{o}0.1889
        & \cellcolor{y}17.4556 & \cellcolor{o}0.8181 & 0.4147
        & \cellcolor{o}26.3409 & \cellcolor{r}0.8432 & 0.2079
        & \cellcolor{y}24.2963 & \cellcolor{o}0.8806 & 0.1759
        & 0.6602 & \cellcolor{y}0.3502 & 12.9 & 487.3 \\

        RVRT~\cite{liang2022recurrent}
        & 18.4333 & 0.6697 & 0.5138
        & 15.3543 & 0.6097 & 0.7564
        & 18.2796 & 0.5680 & 0.4229
        & 18.8215 & 0.6561 & 0.4133
        & 3.6572 & 1.3537 & 13.6 & 1136.9 \\

        VRT~\cite{liang2024vrt}
        & 22.9900 & 0.8547 & 0.2540
        & 17.1188 & 0.7853 & 0.4572
        & 24.4354 & 0.7750 & 0.2354
        & 23.9642 & \cellcolor{y}0.8643 & 0.1842
        & 0.8779 & 0.4112 & 18.3 & 6413.7 \\

        \midrule

        ViWS-Net~\cite{yang2023video}
        & 26.0655 & \cellcolor{y}0.8795 & \cellcolor{r}0.1803
        & \cellcolor{r}18.0241 & \cellcolor{r}0.8222 & \cellcolor{r}0.3854
        & 24.4054 & 0.7875 & \cellcolor{r}0.1870
        & 24.0819 & 0.8492 & \cellcolor{o}0.1687
        & \cellcolor{o}0.6523 & \cellcolor{o}0.3137 & 57.8 & 746.4 \\

        AverNet~\cite{zhao2024avernet}
        & 19.4860 & 0.7204 & 0.4200
        & 16.6030 & 0.6623 & 0.6935
        & 22.2624 & 0.7039 & 0.2988
        & 19.5356 & 0.6004 & 0.4293
        & 4.5815 & 1.1328 & 41.3 & 179.1 \\

        FaverNet~\cite{zhao2026favernet}
        & 21.8371 & 0.7418 & 0.3935
        & 16.7276 & 0.6513 & 0.6755
        & 20.5144 & 0.6606 & 0.3518
        & 21.5786 & 0.6954 & 0.3520
        & 1.7529 & 1.1001 & 13.4 & 1570.8 \\

        \midrule

        \textbf{Ours}
        & \cellcolor{r}29.6102 & \cellcolor{r}0.9130 & \cellcolor{y}0.1926
        & 17.2523 & \cellcolor{y}0.8123 & \cellcolor{o}0.4058
        & \cellcolor{r}26.4682 & \cellcolor{o}0.8328 & \cellcolor{y}0.2002
        & \cellcolor{r}24.9065 & \cellcolor{r}0.8865 & \cellcolor{y}0.1715
        & \cellcolor{r}0.4770 & \cellcolor{r}0.2952 & 17.6 & 277.7 \\

        \bottomrule
    \end{tabular}
    \end{adjustbox}
\end{table*}

\subsection{Motion-Aligned Latent-State Dynamics}

Exploiting the complementary evidence from neighbouring frames requires accounting for inter-frame motion. We model memory evolution along motion trajectories
(\cref{fig:framework}). Let $\mathbf{z}(\mathbf{r},\tau)\in\mathbb{C}^{d_z}$ be a latent state field, where $\mathbf{r}\in\Omega\subset\mathbb{R}^{2}$ is a spatial coordinate and $\tau$ increases in the chosen propagation direction. For a motion field $\boldsymbol{\nu}(\mathbf{r},\tau)\in\mathbb{R}^{2}$ and learned feature input $\mathbf{u}_{\theta}(\mathbf{r},\tau)\in\mathbb{R}^{d_u}$,
we posit
\begin{equation}
\frac{\partial\mathbf{z}}{\partial\tau}
+\underbrace{(\boldsymbol{\nu}\cdot\nabla)\mathbf{z}}_{\text{transport}}
=\underbrace{\mathsf{A}\mathbf{z}}_{\text{reaction}}
+\underbrace{\mathsf{B}\mathbf{u}_{\theta}}_{\text{forcing}},
\label{eq:transport_reaction}
\end{equation}
with $\mathsf{A}\in\mathbb{C}^{d_z\times d_z}$ and $\mathsf{B}\in\mathbb{C}^{d_z\times d_u}$ constant during propagation. Here, $(\boldsymbol{\nu}\cdot\nabla)\mathbf{z}$ describes spatial transport induced by scene motion. The reaction term $\mathsf{A}\mathbf{z}$ governs local state evolution, while $\mathsf{B}\mathbf{u}_{\theta}$ introduces current-frame evidence.

To describe this evolution along scene motion, consider a characteristic trajectory satisfying
\begin{equation}
\frac{d\boldsymbol{\chi}}{d\tau}
=\boldsymbol{\nu}(\boldsymbol{\chi}(\tau),\tau).
\label{eq:characteristic}
\end{equation}
Define $\mathbf{z}_{\chi}(\tau) =\mathbf{z}(\boldsymbol{\chi}(\tau),\tau)$ and $\mathbf{u}_{\chi}(\tau) =\mathbf{u}_{\theta}(\boldsymbol{\chi}(\tau),\tau)$. Under suitable regularity, the chain rule gives
\begin{equation}
\begin{aligned}
\frac{d\mathbf{z}_{\chi}}{d\tau}
&=\left[
\frac{\partial\mathbf{z}}{\partial\tau}
+(\boldsymbol{\nu}\cdot\nabla)\mathbf{z}
\right]_{\mathbf{r}=\boldsymbol{\chi}(\tau)}\\
&=\mathsf{A}\mathbf{z}_{\chi}
+\mathsf{B}\mathbf{u}_{\chi}.
\end{aligned}
\label{eq:characteristic_ode}
\end{equation}
Thus, the transport-reaction PDE reduces exactly to a forced temporal ODE along each motion trajectory. The resulting motion-aligned latent state accumulates input-derived information and serves as temporal memory. In discrete videos, the flow-based warping approximates the associated spatial transport.

\subsection{Laplace-Pole Temporal Dynamics}

The homogeneous evolution of the aligned state is governed by the matrix exponential $\exp(\mathsf{A}\tau)$. We parameterize the reaction operator through stable complex eigenmodes, assuming that $\mathsf{A}$ is diagonalizable with stable eigenvalues:
\begin{equation}
\begin{aligned}
\mathsf{A}
&=\mathsf{Q}
\operatorname{blkdiag}_{k=1}^{K}
(p_k I_{d_k})
\mathsf{Q}^{-1},\\
p_k&=-\lambda_k+i\omega_k,\qquad
\lambda_k>0,\quad\omega_k\in\mathbb{R}.
\end{aligned}
\label{eq:prelim_spectrum}
\end{equation}
Here $\mathsf{Q}$ is an invertible eigenvector matrix and $\sum_k d_k=d_z$. Define the modal state $\widetilde{\mathbf{z}}_{\chi} =\mathsf{Q}^{-1}\mathbf{z}_{\chi}$ and effective forcing $\widetilde{\mathbf{u}}_{\chi} =\mathsf{Q}^{-1}\mathsf{B}\mathbf{u}_{\chi} \in\mathbb{C}^{d_z}$.
Each block satisfies
\begin{equation}
\begin{aligned}
\frac{d\widetilde{\mathbf{z}}_{\chi,k}}{d\tau}
&=p_k\widetilde{\mathbf{z}}_{\chi,k}
+\widetilde{\mathbf{u}}_{\chi,k},\\
\widetilde{\mathbf{Z}}_{\chi,k}(s)
&=\frac{
\widetilde{\mathbf{z}}_{\chi,k}(0)
+\widetilde{\mathbf{U}}_{\chi,k}(s)}
{s-p_k},
\end{aligned}
\label{eq:prelim_modal_dynamics}
\end{equation}
where uppercase symbols denote unilateral Laplace transforms in a common region of convergence. The modal resolvent $(s-p_k)^{-1}$ has pole $p_k$, with homogeneous response $e^{p_k\tau}=e^{-\lambda_k\tau}e^{i\omega_k\tau}$. Thus, $\lambda_k$ determines the decay rate and characteristic retention timescale $1/\lambda_k$, while $\omega_k$ determines the angular oscillation frequency.

Let $\ell$ count steps in a propagation pass, take $\Delta>0$, and set $\widetilde{\mathbf{z}}_{\ell,k} =\widetilde{\mathbf{z}}_{\chi,k}(\ell\Delta)$. Holding the effective forcing at $\widetilde{\mathbf{u}}_{\ell,k}$ on $[(\ell-1)\Delta,\ell\Delta)$ gives
\begin{equation}
\begin{aligned}
\widetilde{\mathbf{z}}_{\ell,k}
&=a_k\widetilde{\mathbf{z}}_{\ell-1,k}
+\Phi_k\widetilde{\mathbf{u}}_{\ell,k},\\
a_k&=e^{p_k\Delta},\qquad
\Phi_k=\frac{e^{p_k\Delta}-1}{p_k}.
\end{aligned}
\label{eq:prelim_discrete_dynamics}
\end{equation}
This is the exact zero-order-hold update, with $|a_k|=e^{-\lambda_k\Delta}<1$. For real poles $p_k=-\lambda_k$, the input coefficient becomes $\Phi_k=(1-a_k)/\lambda_k$, so \cref{eq:prelim_discrete_dynamics} reduces to an exponential moving average (EMA) of the effective input $\widetilde{\mathbf{u}}_{\ell,k} /\lambda_k$ with retention factor $a_k$. Complex poles extend this decay-only accumulation with damped oscillatory temporal responses. The effect of pole oscillation is examined in \cref{tab:ablation_components}. A conditional bounded-state guarantee for aligned, gated updates is established in \cref*{app:preliminaries}.

\subsection{Wavelet-Domain Reconstruction Readout}
We then formulate detail reconstruction in a $J$-level wavelet domain, whose decomposition provides spatially localized subbands across scales and orientations. Let $\mathcal{T}_{J}$ and $\mathcal{T}_{J}^{\mathrm{syn}}$ be linear, channelwise $J$-level analysis and synthesis operators with matched boundary handling and perfect reconstruction,
$\mathcal{T}_{J}^{\mathrm{syn}}\mathcal{T}_{J}=I$. For a base frame $Y_t^{\mathrm{base}}$, write
\begin{equation}
\mathcal{T}_{J}(Y_t^{\mathrm{base}})
=\bigl(A_{t,J},\{W_{t,j,o}\}_{j,o}\bigr),
\label{eq:prelim_wavelet_analysis}
\end{equation}
where $A_{t,J}$ is the coarsest approximation block, $j\in\{1,\ldots,J\}$ indexes scales from finest to coarsest, and $o\in\{\mathrm{LH},\mathrm{HL},\mathrm{HH}\}$ indexes detail orientations. 

A subband-conditioned readout combines modal memory representations with local subband features to predict detail residuals $R_{t,j,o}$, as specified in \cref{sec:wavelet_refinement}. By linearity and perfect reconstruction, the output is
\begin{equation}
\begin{aligned}
\hat{Y}_t
&=\mathcal{T}_{J}^{\mathrm{syn}}
\bigl(A_{t,J},
\{W_{t,j,o}+R_{t,j,o}\}_{j,o}\bigr)\\
&=Y_t^{\mathrm{base}}
+\mathcal{T}_{J}^{\mathrm{syn}}
\bigl(0,\{R_{t,j,o}\}_{j,o}\bigr).
\end{aligned}
\label{eq:prelim_wavelet_identity}
\end{equation}
Refinement preserves the coarsest approximation block supplied to synthesis and adds memory-guided detail corrections. This identity also holds for biorthogonal wavelets.
\begin{figure*}[htbp]
    \centering
    \includegraphics[width=\textwidth]{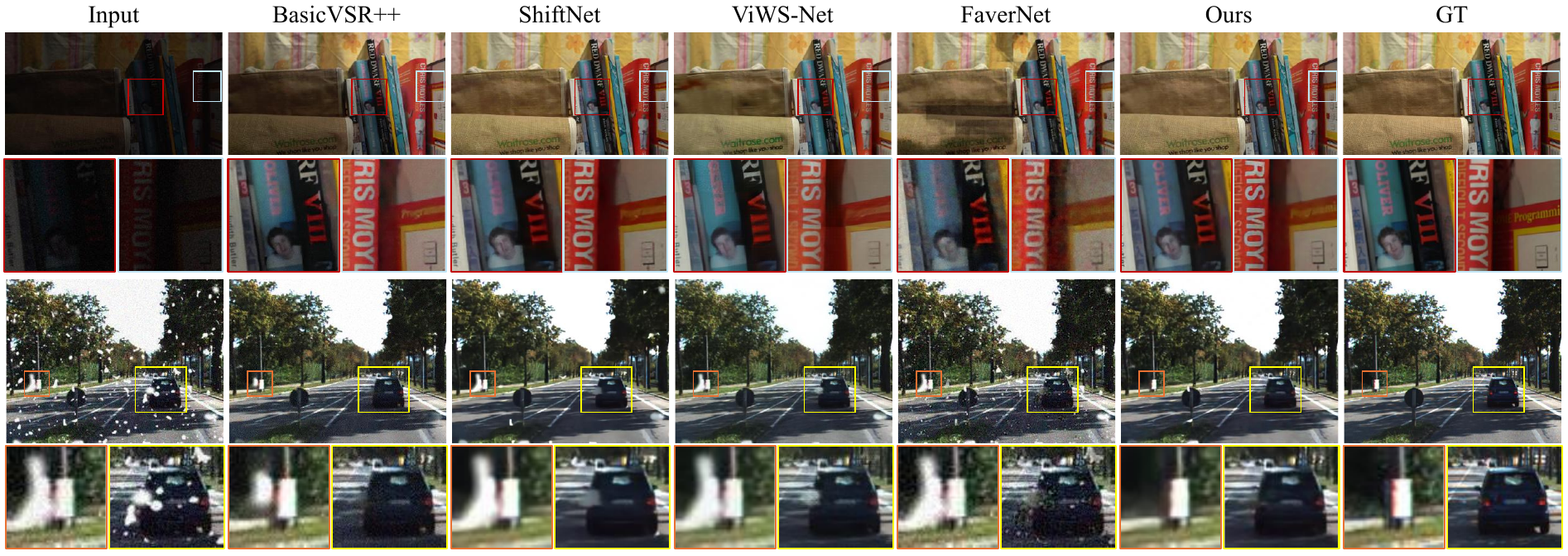}
    \caption{Qualitative comparisons of spatial detail restoration on low-light and snow sequences from our constructed dataset. Colored outlines mark the regions shown in the corresponding enlarged crops, highlighting differences in text legibility, fine structures, object boundaries, and residual degradation artifacts.}
    \label{fig:qualitative_comparison}
\end{figure*}

\section{Methodology} 
\label{sec:method}

MoLaW adopts a bidirectional propagation approach (e.g., AverNet~\cite{zhao2024avernet}) with the motion-aligned Laplace-pole memory and wavelet-domain reconstruction, where it generates base restorations $Y_t^{\mathrm{base}}$ and recurrent propagation maintains motion-aligned modal states. A wavelet-domain readout utilizes their updated representations with local subband features to predict detail residuals across scales and orientations.

\subsection{Motion-Aligned Laplace-Pole Memory}
\label{sec:pole_memory}

\vspace{1mm}\noindent \textbf{Pole parameterization.} We realize the modal dynamics in \cref{eq:prelim_modal_dynamics} via $K$ complex spatial state maps $\mathbf{z}_{t,k}\in \mathbb{C}^{d_s\times h\times w}$, whose per-location vectors correspond to the modal states $\widetilde{\mathbf{z}}_{\ell,k}$ with $d_k=d_s$ and $d_z=Kd_s$. Here, $t$ indexes video frames, $\ell$ indexes steps in a propagation pass, and $h\times w$ denotes the quarter-resolution feature grid. We parameterize each pole $p_k=-\lambda_k+i\omega_k$ as
\begin{equation}
\lambda_k=\operatorname{softplus}(\widetilde{\lambda}_k)
+\epsilon,\quad
\omega_k=\pi\sigma(\widetilde{\omega}_k),
\label{eq:pole_parameterization}
\end{equation} 
where $\widetilde{\lambda}_k,\widetilde{\omega}_k \in\mathbb{R}$ are trainable parameters, $\sigma$ is the sigmoid function, and $\epsilon>0$. With $\Delta=1$, this parameterization constrains $\omega_k$ to $(0,\pi)$. The poles are learned globally and shared across frames, videos, and propagation passes. We use $a_k$ and $\Phi_k$ from \cref{eq:prelim_discrete_dynamics}. The modal input is parameterized channelwise as $b_k\odot\mathbf{u}_{t,k}$, where $\mathbf{u}_{t,k}\in\mathbb{R}^{d_s\times h\times w}$ denotes the input features and $b_k\in\mathbb{C}^{d_s}$ contains learned complex input weights. This specifies the modal input map independently of the spectral decomposition of $\mathsf{A}$.

\vspace{1mm}\noindent
\textbf{Motion-aligned updates and propagation readout.}
For clarity, we describe forward propagation. Backward propagation applies the same operations in reverse temporal order using the corresponding optical flow. Each propagation pass maintains separate states and read/write parameters while sharing the pole bank.

Let $f_t\in\mathbb{R}^{C\times h\times w}$ denote the current spatial feature, $v_t$ the recurrent feature aligned by flow-guided deformable convolution, and $s_t$ the preceding spatial feature warped to the current frame. We construct each modal input $\mathbf{u}_{t,k}$ from $[f_t,v_t,f_t-s_t]$. The read, write, and alignment logits $(\ell^\rho_{t,k},\ell^w_{t,k},\ell^a_t)$ are predicted from current and aligned features, warped-memory features, reliability maps, and an input-derived frame descriptor. Let $g_t\in[0,1]^{h\times w}$ denote geometric reliability computed from warping validity and forward--backward flow consistency. The gates are 
\begin{equation}
\begin{aligned}
\rho_{t,k}=g_t\sigma(\ell^\rho_{t,k}), w_{t,k}&=\sigma(\ell^w_{t,k}), q_t =g_t\sigma(\ell^a_t).
\end{aligned}
\label{eq:pole_gates}
\end{equation}
The read gate $\rho_{t,k}$ independently scales the historical readout from mode $k$, the write gate $w_{t,k}$ controls its current input, and the alignment gate $q_t$ scales $v_t$. The aligned state update is
\begin{equation}
\begin{aligned}
h_{t,k}
&=a_k\bigl[g_t\odot\mathcal{W}_{d_t}(z_{t-1,k})\bigr],\\
z_{t,k}
&=h_{t,k}+
\Phi_k\bigl[b_k\odot(w_{t,k}\odot\mathbf{u}_{t,k})\bigr].
\end{aligned}
\label{eq:pole_recurrence}
\end{equation}
Here, $\mathcal{W}_{d_t}$ bilinearly warps the state from frame $t-1$ to frame $t$, while $g_t$ suppresses unreliable transported history. The write gate controls the current modal input, which is incorporated after alignment. Each propagation pass starts with zero memory and $g_t=0$ at its first processed frame.

For recurrent propagation, we read the aligned pre-write state $h_{t,k}$, while the updated state $z_{t,k}$ is retained for subsequent propagation. The resulting real-valued memory feature $m_t$ is combined with the aligned recurrent feature $v_t$ to form the temporal context $v_t^{\mathrm{ctx}}\in\mathbb{R}^{C\times h\times w}$:
\begin{equation}
\begin{aligned}
m_t
&=\mathcal{P}_{\mathrm{out}}\!\left(
\operatorname{GN}\!\left(
\operatorname{cat}_k[
\rho_{t,k}\operatorname{real}(c_k\odot h_{t,k})
]\right)\right),\\
v_t^{\mathrm{ctx}}
&=q_t v_t+\tanh(\eta)m_t.
\end{aligned}
\label{eq:pole_readout}
\end{equation}
Here, $c_k\in\mathbb{C}^{d_s}$ is a learned complex readout vector, $\operatorname{real}(\cdot)$ extracts the real part elementwise, and $\operatorname{cat}_k$ concatenates modes. Group normalization $\operatorname{GN}$ and the learned projection $\mathcal{P}_{\mathrm{out}}$ produce $m_t$, whose contribution is controlled by $\eta$. The propagation block combines $v_t^{\mathrm{ctx}}$ with $f_t$ and features from earlier passes.

\begin{figure*}[htbp]
    \centering
    \includegraphics[width=\textwidth]{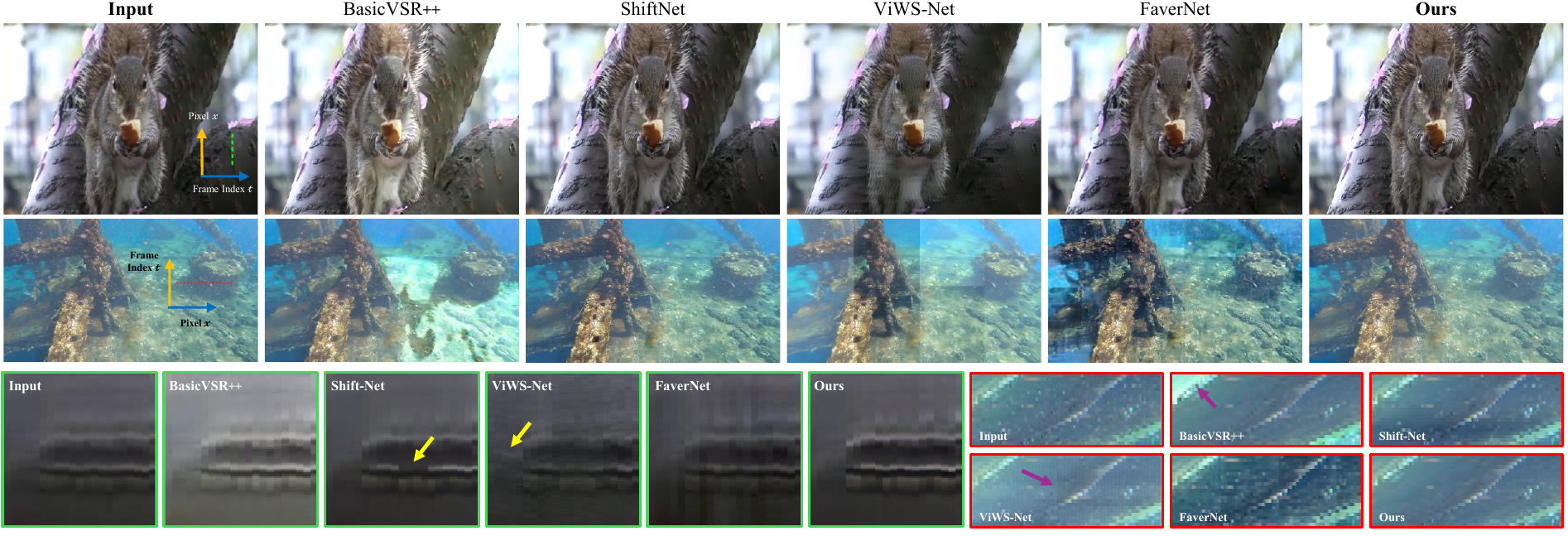}
    \caption{Spatial and temporal comparisons. The first two rows show input and restored frames from VideoLQ and OceanXplore, respectively. The lower panels show the corresponding spatiotemporal slices, formed by stacking the marked scanlines across frames. Yellow arrows highlight bark-trace discontinuities and artifacts, while purple arrows highlight excessive brightening and streaking.}
    \label{fig:temporal_consistency}
\end{figure*}

\subsection{Pole Mixing for Wavelet Refinement}
\label{sec:wavelet_refinement}

Unlike propagation readouts, which uses aligned pre-write states $h_{t,k}$, wavelet reconstruction operates on updated modal states $z_{t,k}$ after current-frame inputs have been incorporated. For each frame, spatially varying fusion weights predicted from propagation features and alignment reliability combine the updated forward and backward states from the second propagation round and their corresponding read gates, yielding $\bar z_{t,k}$ and $\bar\rho_{t,k}$.

\vspace{1mm}\noindent \textbf{Memory representations.}
We form a pole-aware memory feature map $V_{t,k}\in\mathbb{R}^{D\times h\times w}$ as
\begin{equation}
V_{t,k}=
\bar\rho_{t,k}\bigl(
\mathcal{P}_{V}(
[\operatorname{real}\bar z_{t,k},
\operatorname{imag}\bar z_{t,k}]
)
+\mathcal{E}(e_k)
\bigr),
\label{eq:pole_values}
\end{equation}
where $\operatorname{imag}$ gives imaginary component and $[\cdot,\cdot]$ the concatenation. Here, $\mathcal{P}_{V}$ projects the concatenated state components to $D$ channels. The vector $e_k=[-\log\lambda_k,\omega_k/\pi]$ encodes the log nominal retention time and normalized oscillation frequency. The learned mapping $\mathcal{E}$ embeds $e_k$ into $\mathbb{R}^{D}$.

\vspace{1mm}\noindent \textbf{Local subband features.}
Let $X_{t,j,o}$ and $W_{t,j,o}$ denote the detail coefficients of the degraded input and base restoration. A local encoder forms a guide $G_{t,j,o}$ from these coefficients, their signed and absolute differences, and auxiliary context summarizing input--base discrepancies and flow-aligned temporal differences. Projection and bilinear resizing then map the guide to $L_{t,j,o}\in\mathbb{R}^{D\times h\times w}$ on the memory grid.

\vspace{1mm}\noindent
\textbf{Frame- and subband-conditioned pole mixing.}
We predict mixing weights from the local guide, memory features, and subband identity. Let $\operatorname{GAP}$ denote spatial global average pooling and $e_{j,o}\in\mathbb{R}^{D}$ a learned scale--orientation embedding. We thus form a conditioning vector $d_{t,j,o}$ and predict the mixing matrix as
\begin{equation}
\begin{aligned}
d_{t,j,o}
&=\operatorname{GAP}(L_{t,j,o})
+\frac{1}{K}\sum_{k=1}^{K}
\operatorname{GAP}(V_{t,k})+e_{j,o},\\
\Pi_{t,j,o}
&=\operatorname{softmax}_{\mathrm{row}}
\left(\mathcal{M}(d_{t,j,o})\right).
\end{aligned}
\label{eq:pole_mixing}
\end{equation}
Here, $\mathcal{M}$ is an MLP and $\Pi_{t,j,o}\in\mathbb{R}^{K\times K}$ is row-normalized, specific to each frame and subband, and shared across spatial positions. For the output mixture $q$, we aggregate the $K$ memory representations as
\begin{equation}
\begin{aligned}
\widetilde V_{t,j,o,q}
&=\sum_{k=1}^{K}
\Pi_{t,j,o}[q,k]V_{t,k},\\
F_{t,j,o}
&=\mathcal{P}_{\mathrm{mix}}\!\left(
\operatorname{cat}_q\widetilde V_{t,j,o,q}
\right),\\
P_{t,j,o}
&=\mathcal{A}_j\!\left(
\mathcal{C}(F_{t,j,o}+L_{t,j,o})
\right).
\end{aligned}
\label{eq:mixed_pole_context}
\end{equation}
Here, $\mathcal{P}_{\mathrm{mix}}$ projects the concatenated mixtures to $D$ channels, $\mathcal{C}$ processes their sum with the local features, and the scale adapter $\mathcal{A}_j$ maps the result to the subband resolution. Since each row of $\Pi_{t,j,o}$ defines a normalized distribution over source modes, each mixture is a subband-conditioned expectation over representations of accumulated temporal evidence, as detailed in \cref*{sec:supp_conditional_readout}. This mixing adapts the reconstruction readout without modifying the recurrent pole dynamics.

\vspace{1mm}\noindent
\textbf{Directional detail correction.}
A fusion network $\mathcal{F}_j$ then combines the local guide and mixed memory context into a spatial conditioning feature $S_{t,j,o}=\mathcal{F}_j([G_{t,j,o},P_{t,j,o}])$. At each scale $j$, a restoration module encodes the input and base subbands across all three orientations, their differences, and auxiliary context into a shared feature $U_{t,j}$. An orientation-specific output head $\mathcal{H}_{j,o}$ then predicts the detail residual:
\begin{equation}
R_{t,j,o}=
\mathcal{H}_{j,o}\!\left(
U_{t,j}\odot(1+\gamma_{t,j,o})
+\beta_{t,j,o}
\right),
\label{eq:wavelet_expert}
\end{equation}
where $\gamma_{t,j,o}$ and $\beta_{t,j,o}$ scale and shift $U_{t,j}$, respectively. Both modulation parameters combine spatial terms predicted from $S_{t,j,o}$ with terms derived from input-dependent frame and clip features. The predicted residuals are added to $W_{t,j,o}$, and each final frame is reconstructed by \cref{eq:prelim_wavelet_identity}.

\section{Experiments}
We evaluate MoLaW and baselines on two scenarios: first, paired videos with compound, time-varying degradations, constructed from BVI-RLV~\cite{lin2024bvi}, RainMotion~\cite{wang2022rethinking}, REVIDE~\cite{zhang2021learning}, and KITTI-snow~\cite{yang2023video}, covering low light, rain, haze, and snow, respectively. Source-wise statistics and the full synthesis protocol are provided in \cref*{tab:dataset_composition,sec:supp_video_synthesis}. Second, on the real-world videos without paired references (VideoLQ~\cite{chan2022investigating} and OceanXplore~\cite{wang2026oceanxl} for underwater). Additional ablation studies and controlled comparisons are included for validating the design.

\begin{figure*}[!tbhp]
    \centering
    \includegraphics[width=\linewidth]{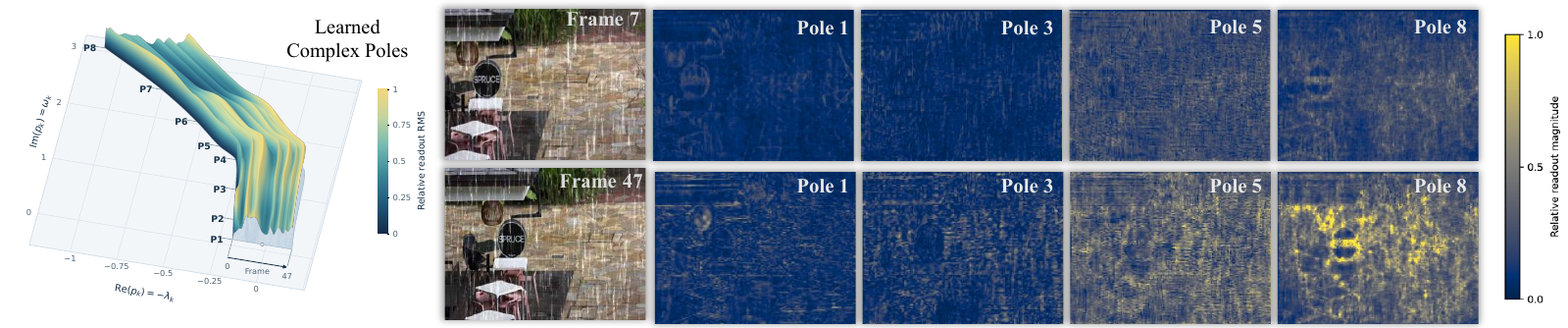}
    \caption{Learned poles and their readouts across frames $0$--$47$. \textbf{Left:} The manifold follows $p_k=-\lambda_k+\mathrm{i}\omega_k$ in the complex plane, with frame time across its width. Surface height and color show the readout RMS, normalized by each pole's maximum over the sequence. \textbf{Right:} Input frames $7$ and $47$ and relative spatial readout maps for poles ($1$, $3$, $5$, $8$). Each pole uses the same color scale for both frames.}
    \label{fig:pole_vis}
\end{figure*}

\begin{table}[!htbp]
\centering
\caption{VideoLQ and OceanXplore results. $^{\clubsuit}$BasicVSR++ and AverNet use 4-frame sliding-window inference with 2-frame overlap for numerical stability. Additional results are in \cref*{tab:supp_videolq_all}.}
\label{tab:videolq_nogt}

\footnotesize
\setlength{\tabcolsep}{2.5pt}

\begin{tabular}{lcccc}
\toprule

\multicolumn{5}{c}{\textbf{VideoLQ}} \\
\cmidrule(lr){1-5}

Method
& NIQE$\downarrow$
& MUSIQ$\uparrow$
& CLIP-IQA$\uparrow$
& DOVER$\uparrow$ \\
\midrule

WDiffusion~\cite{ozdenizci2023restoring}
& 4.4242
& 59.5831
& \cellcolor{o}0.3540
& 0.4174 \\

TransWeather~\cite{valanarasu2022transweather}
& 4.9863
& 58.9185
& 0.3131
& 0.4049 \\

AirNet~\cite{li2022all}
& \cellcolor{r}3.8273
& 39.7851
& 0.1418
& 0.1129 \\

PromptIR~\cite{potlapalli2023promptir}
& 5.0747
& 57.8514
& 0.2935
& 0.3938 \\
\midrule

BasicVSR++~\cite{chan2022basicvsr++}
& 4.4871
& 60.4973
& 0.3238
& 0.4164 \\

ShiftNet~\cite{li2023simple}
& 5.1299
& \cellcolor{o}60.8211
& 0.3260
& \cellcolor{r}0.4445 \\

RVRT~\cite{liang2022recurrent}
& \cellcolor{o}4.0395
& 57.6272
& 0.2805
& 0.3515 \\

VRT~\cite{liang2024vrt}
& 4.7528
& 59.4920
& 0.2805
& 0.3969 \\
\midrule

ViWS-Net~\cite{yang2023video}
& 4.9413
& 59.3451
& \cellcolor{y}0.3419
& \cellcolor{y}0.4214 \\

AverNet~\cite{zhao2024avernet}
& 4.2729
& \cellcolor{y}60.5982
& 0.3241
& 0.3803 \\

FaverNet~\cite{zhao2026favernet}
& \cellcolor{y}4.2726
& 59.5722
& 0.3185
& 0.3793 \\
\midrule

\textbf{Ours}
& 4.8037
& \cellcolor{r}61.2804
& \cellcolor{r}0.3714
& \cellcolor{o}0.4259 \\

\midrule[0.6pt]
\multicolumn{5}{c}{\textbf{OceanXplore}} \\
\cmidrule(lr){1-5}

Method
& NIQE$\downarrow$
& MUSIQ$\uparrow$
& CLIP-IQA$\uparrow$
& DOVER$\uparrow$ \\
\midrule

WDiffusion~\cite{ozdenizci2023restoring}
& 3.6941
& 51.5512
& \cellcolor{y}0.3370
& 0.6336 \\

TransWeather~\cite{valanarasu2022transweather}
& 4.1636
& 50.3207
& 0.3223
& \cellcolor{o}0.6379 \\

AirNet~\cite{li2022all}
& 4.9157
& 32.5427
& 0.2911
& 0.1150 \\

PromptIR~\cite{potlapalli2023promptir}
& 4.1924
& 46.8124
& 0.2483
& 0.5619 \\
\midrule

$^{\clubsuit}$BasicVSR++~\cite{chan2022basicvsr++}
& 3.7399
& \cellcolor{y}53.1407
& 0.3137
& 0.6273 \\

ShiftNet~\cite{li2023simple}
& 4.3271
& \cellcolor{o}53.3700
& \cellcolor{r}0.3781
& \cellcolor{y}0.6347 \\

RVRT~\cite{liang2022recurrent}
& \cellcolor{y}3.3193
& 47.5885
& 0.2537
& 0.4998 \\

VRT~\cite{liang2024vrt}
& 4.0530
& 50.5147
& 0.2770
& 0.5900 \\
\midrule

ViWS-Net~\cite{yang2023video}
& 4.8461
& 50.1173
& 0.3031
& 0.6197 \\

$^{\clubsuit}$AverNet~\cite{zhao2024avernet}
& \cellcolor{r}3.2999
& 50.6431
& 0.2753
& 0.6018 \\

FaverNet~\cite{zhao2026favernet}
& \cellcolor{o}3.3041
& 49.6312
& 0.2495
& 0.5825 \\
\midrule

\textbf{Ours}
& 4.3609
& \cellcolor{r}54.0815
& \cellcolor{o}0.3726
& \cellcolor{r}0.6425 \\

\bottomrule
\end{tabular}
\end{table}

\subsection{Experimental Settings}
\label{experimental_settings}
For the former scenario, we report PSNR, SSIM~\cite{wang2004image}, and LPIPS~\cite{zhang2018unreasonable} for reconstruction quality, together with warping error (WE)~\cite{lai2018learning} and tLPIPS~\cite{chu2020learning} for temporal consistency. We report the mean WE and tLPIPS scores across $42$ test clips, with each clip weighted equally. For the latter scenario, we adopt the no-reference metrics NIQE~\cite{mittal2012making}, MUSIQ~\cite{ke2021musiq}, CLIP-IQA~\cite{wang2023exploring}, and DOVER~\cite{wu2023exploring}, with scores averaged equally over videos. Training details are provided in~\cref*{sec:supp_training}.

\noindent
\textbf{Baselines.}
We compare MoLaW against (i) image-based restoration models (WDiffusion~\cite{ozdenizci2023restoring}, TransWeather~\cite{valanarasu2022transweather}, AirNet~\cite{li2022all}, PromptIR~\cite{potlapalli2023promptir}), (ii) traditional video restoration models (BasicVSR++~\cite{chan2022basicvsr++}, ShiftNet~\cite{li2023simple}, RVRT~\cite{liang2022recurrent}, VRT~\cite{liang2024vrt}), and (iii) SOTA AVR methods (ViWS-Net~\cite{yang2023video}, AverNet~\cite{zhao2024avernet}, FaverNet~\cite{zhao2026favernet}). Here, LaverNet~\cite{zhao2025lavernet} and ORCANet~\cite{li2026all} are excluded due to unavailable or incomplete official implementations. All baselines are retrained on the same training split following their training recipes.

\subsection{Comparison Experiments}

\textbf{Performance comparison.}
\cref{tab:weather_comparison} demonstrates that MoLaW achieves its largest PSNR gain on low-light sequences, improving by 2.27~dB over the strongest baseline. It leads PSNR on rain and snow, while haze remains more challenging. MoLaW reaches the lowest overall WE and tLPIPS, indicating improved temporal consistency. On real-world videos, as shown in \cref{tab:videolq_nogt}, it ranks first in MUSIQ and top two in CLIP-IQA and DOVER on both datasets.

\vspace{1mm}\noindent
\textbf{Qualitative comparison.}
\cref{fig:qualitative_comparison} compares the spatial detail restoration on low-light and snow sequences. MoLaW makes ``OLIVER'' clearly recognizable and resolves the letters ``m'' and ``i'' more distinctly than competing methods. It also removes residual snowflakes near the car and streetlamp, including a large flake retained by baselines, consistent with the selective use of motion-aligned temporal information. \cref{fig:temporal_consistency} compares restored frames and their corresponding spatiotemporal slices on VideoLQ and OceanXplore. MoLaW preserves more continuous bark traces and consistent intensity in VideoLQ, avoiding discontinuities, artifacts, and brightness variations observed in competing methods. On OceanXplore, it suppresses noise-like marine snow and retains cleaner scene traces, whereas other methods exhibit excessive brightening, streaking, or irregular intensity bands. Additional results are provided in \cref*{sec:supp_rain_haze}.

\subsection{Controlled Experiments}

\textbf{Component-wise ablations.}
\cref{tab:ablation_components} indicates that removing MLM (B) and replacing it with ConvGRU~\cite{ballas2015delving} (F) reduces PSNR by 1.03 and 0.55~dB. Unlike the ConvGRU's gated nonlinear updates, MLM explicitly parameterizes temporal modes through globally learned complex poles, whose decay and oscillation characteristics are exposed to subband-conditioned readout. This allows each subband to combine the temporal responses according to its reconstruction context. The parameter-matched zero-frequency control (D) yields decay-only EMA-style updates and reduces PSNR by 0.74~dB, confirming the benefit of oscillatory modes, which provide richer temporal responses for memory readout. By removing WR (C) or replacing it with a multiscale CNN (E) reduces PSNR by 2.18 and 1.38~dB, respectively, while worsening both temporal metrics. Unlike the generic multiscale CNN, wavelets explicitly organize detail components by scale and orientation, allowing each subband to condition its readout of shared temporal representations.

\begin{table}[!t]
\centering
\caption{Ablations and controls of motion-aligned Laplace-pole memory (MLM) and wavelet refinement (WR). (D) sets $\omega_k$ to $0$ for all poles. (E) replaces the WR with multiscale CNNs, while (F) replaces pole memory with ConvGRU. (D)-(F) are retrained with matched parameter budgets to the full model. WE and tLPIPS are reported at $10^{-2}$ and $10^{-1}$, respectively.}
\label{tab:ablation_components}
\footnotesize
\setlength{\tabcolsep}{2.5pt}
\begin{tabularx}{\columnwidth}{@{}lcc*{4}{>{\centering\arraybackslash}X}@{}}
\toprule
Var. & MLM & WR & PSNR$\uparrow$ & SSIM$\uparrow$ & \shortstack{WE$\downarrow$} & \shortstack{tLPIPS$\downarrow$} \\
\midrule
A & \ding{55} & \ding{55} & 22.0989 & 0.7551 & 0.8998 & 0.4765 \\
B & \ding{55} & \ding{51} & 23.4292 & \cellcolor{o}0.8464 & \cellcolor{y}0.5289 & \cellcolor{y}0.3174 \\
C & \ding{51} & \ding{55} & 22.2819 & 0.7645 & 0.8223 & 0.4866 \\
\midrule
D & -- & \ding{51} & \cellcolor{y}23.7192 & \cellcolor{y}0.8456 & 0.6133 & 0.3988 \\
E & \ding{51} & -- & 23.0812 & 0.7854 & 0.6098 & 0.3980 \\
F & -- & \ding{51} & \cellcolor{o}23.9162 & 0.8408 & \cellcolor{o}0.5014 & \cellcolor{o}0.3018 \\
\midrule
\textbf{Full} & \ding{51} & \ding{51} & \cellcolor{r}24.4634 & \cellcolor{r}0.8573 & \cellcolor{r}0.4770 & \cellcolor{r}0.2952 \\
\bottomrule
\end{tabularx}
\end{table}

\vspace{1mm}\noindent\textbf{Pole-dependent readout analysis.}
\cref{fig:pole_vis} illustrates temporal and spatial diversity of learned modes. Although the pole parameters are globally learned, their readout strength varies across frames. From frame 7 to frame 47, the readout RMS increases by factors of $1.68$ and $2.00$ for poles 1 and 8, respectively. The spatial maps further reveal distinct mode responses: poles 1 and 8 both respond around the sign at frame 7, but at frame 47, pole 1 emphasizes the adjacent circular structure, whereas pole 8 responds more intensely to the sign. These demonstrate that shared temporal modes provide complementary spatial representations with varying readout strengths.

\begin{figure}[htbp]
    \centering
    \includegraphics[width=\columnwidth]{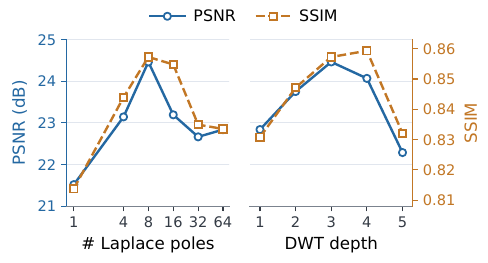}
    \caption{Effect of the number of Laplace poles $K$ (left) and wavelet decomposition depth $J$ (right) on PSNR and SSIM, evaluated on the constructed test set.}
    \label{fig:hyperparameters}
\end{figure}

\subsection{Hyperparameter Analysis}
\label{sec:hyperparameter_analysis}

\noindent \textbf{Number of Laplace Poles.}
With $K=1$, the modal core has one intrinsic decay rate and oscillation frequency, and normalized mixing has unit weight. More poles provide memory representations with varied temporal responses for subband-conditioned readout. Closely spaced poles, however, can produce similar responses over finite clips, while state size grows linearly with $K$ and each mixing matrix contains $K^2$ coefficients. 

\vspace{1mm}\noindent \textbf{Wavelet Decomposition Depth.}
Increasing $J$ extends the memory-guided correction to coarser detail components. For $256\times256$ crops, $J=3$ reaches a $32\times32$ detail grid, whereas deeper levels add $16\times16$ and $8\times8$ grids. Each additional level also requires subband-conditioned readout and refinement. In \cref{fig:hyperparameters}, PSNR peaks at $J=3$, while $J=4$ slightly improves SSIM but lowers PSNR. These results suggest that extending correction to coarser scales adds computation without consistent restoration gains.
\section{Conclusion}
This work explores selective retention and use of motion-aligned temporal information for all-in-one video restoration. The forced transport--reaction formulation describes latent-state evolution along motion trajectories, with stable complex Laplace poles providing distinct decay timescales and oscillatory responses. Wavelet-domain readout adapts shared temporal representations to local detail components across scales and orientations. On the constructed dataset, MoLaW achieves the highest PSNR on low-light, rain, and snow sequences and the lowest overall WE and tLPIPS among evaluated methods. Real-world evaluations on VideoLQ and OceanXplore show competitive perceptual quality. Ablations and matched controls further demonstrate complementary contributions from pole-based dynamics and wavelet refinement: complex oscillatory poles improve over decay-only updates, while wavelets outperform a multiscale CNN replacement. Nevertheless, globally shared complex poles remain fixed across frames and degradation conditions. Future work will investigate stable, frame-wise input-conditioned pole adaptation to adjust retention timescales and oscillatory responses as degradations evolve.

\section{LLM Usage Statement}
We used ChatGPT 6 to assist with manuscript polishing, including language editing, checks of formatting, citations, and cross-references. The authors take full responsibility for the accuracy of all claims, proofs, citations, and experimental results.

\section*{Acknowledgements}
This work was supported by EPSRC NIA (UKRI241).
{\small
\bibliographystyle{ieeenat_fullname}
\bibliography{main}
}
\clearpage
\setcounter{page}{1}
\renewcommand{\thepage}{S\arabic{page}}
\setcounter{section}{0}\setcounter{table}{0}\setcounter{figure}{0}\setcounter{equation}{0}
\renewcommand{\thesection}{S\arabic{section}}\renewcommand{\thetable}{S\arabic{table}}
\renewcommand{\thefigure}{S\arabic{figure}}\renewcommand{\theequation}{S\arabic{equation}}
\renewcommand{\theHsection}{S\arabic{section}}\renewcommand{\theHtable}{S\arabic{table}}
\renewcommand{\theHfigure}{S\arabic{figure}}\renewcommand{\theHequation}{S\arabic{equation}}
\maketitlesupplementary

\section{Derivations for the Preliminary Formulation}
\label{app:preliminaries}
We derive the identities and bounded-state property used in \cref{sec:preliminaries}. The temporal analysis treats the aligned feature input as prescribed. Its stability result concerns modal memory under bounded forcing, rather than the complete nonlinear restoration network.

\subsection{Reduction Along Motion Characteristics}
\label{app:characteristics}
Assume $\boldsymbol{\nu}$ is continuous in propagation time and locally Lipschitz in space, uniformly on compact time intervals. Each initial location then admits a locally unique characteristic satisfying \cref{eq:characteristic}. For continuously differentiable $\mathbf{z}$, restrict attention to intervals on which the motion and memory fields are defined along the characteristic. The matrices $\mathsf{A}$ and $\mathsf{B}$ are constant during propagation.

For $\boldsymbol{\chi}(\tau_0)=\mathbf{r}_0$, the chain rule gives
\begin{equation}
\begin{aligned}
\frac{d\mathbf{z}_{\chi}}{d\tau}
&=\left[\frac{\partial\mathbf{z}}{\partial\tau}
+\left(\frac{d\boldsymbol{\chi}}{d\tau}\cdot\nabla\right)\mathbf{z}
\right]_{\mathbf{r}=\boldsymbol{\chi}(\tau)}\\
&=\left[\frac{\partial\mathbf{z}}{\partial\tau}
+(\boldsymbol{\nu}\cdot\nabla)\mathbf{z}
\right]_{\mathbf{r}=\boldsymbol{\chi}(\tau)}\\
&=\mathsf{A}\mathbf{z}_{\chi}+\mathsf{B}\mathbf{u}_{\chi}.
\end{aligned}
\label{eq:app_characteristic_chain}
\end{equation}
This proves \cref{eq:characteristic_ode}. Multiplication by $e^{-\mathsf{A}\tau}$ gives
$\frac{d}{d\tau}(e^{-\mathsf{A}\tau}\mathbf{z}_{\chi})=e^{-\mathsf{A}\tau}\mathsf{B}\mathbf{u}_{\chi}$.
Integrating yields
\begin{equation}
\begin{aligned}
\mathbf{z}_{\chi}(\tau)
&=e^{\mathsf{A}(\tau-\tau_0)}\mathbf{z}_{\chi}(\tau_0)\\
&\quad+\int_{\tau_0}^{\tau}
e^{\mathsf{A}(\tau-\eta)}\mathsf{B}\mathbf{u}_{\chi}(\eta)\,d\eta.
\end{aligned}
\label{eq:app_matrix_variation_constants}
\end{equation}
For piecewise continuous inputs, this solution is absolutely continuous and satisfies the aligned ODE almost everywhere, including under zero-order hold. Discrete warping approximates the spatial transport. It is not part of this exact characteristic identity.

\subsection{Laplace Representation and Pole Modes}
\label{app:laplace_modal}
Set $\tau_0=0$. For Laplace analysis, assume the aligned system is defined for $\tau\geq0$ and its input is piecewise continuous and of exponential order. Let $\mathbf{Z}_{\chi}(s)$ and $\mathbf{U}_{\chi}(s)$ denote the unilateral Laplace transforms of the aligned state and input. In a common right half-plane of convergence, integration by parts gives
\begin{equation}
\begin{aligned}
\int_0^{\infty} e^{-s\tau}\frac{d\mathbf{z}_{\chi}}{d\tau}\,d\tau
&=s\mathbf{Z}_{\chi}(s)-\mathbf{z}_{\chi}(0),\\
(sI-\mathsf{A})\mathbf{Z}_{\chi}(s)
&=\mathbf{z}_{\chi}(0)+\mathsf{B}\mathbf{U}_{\chi}(s).
\end{aligned}
\label{eq:app_laplace_derivative}
\end{equation}
Wherever $sI-\mathsf{A}$ is invertible in that region,
\begin{equation}
\mathbf{Z}_{\chi}(s)=(sI-\mathsf{A})^{-1}
\bigl(\mathbf{z}_{\chi}(0)+\mathsf{B}\mathbf{U}_{\chi}(s)\bigr).
\label{eq:app_matrix_laplace}
\end{equation}
Thus, the initial-state contribution is retained.

Under \cref{eq:prelim_spectrum}, write $\mathsf{A}=\mathsf{Q}\mathsf{\Lambda}\mathsf{Q}^{-1}$ with $\mathsf{\Lambda}=\operatorname{blkdiag}_{k=1}^{K}(p_kI_{d_k})$. Since $\mathsf{Q}$ is constant, the definitions $\widetilde{\mathbf{z}}_{\chi}=\mathsf{Q}^{-1}\mathbf{z}_{\chi}$ and $\widetilde{\mathbf{u}}_{\chi}=\mathsf{Q}^{-1}\mathsf{B}\mathbf{u}_{\chi}$ give
\begin{equation}
\begin{aligned}
\frac{d\widetilde{\mathbf{z}}_{\chi}}{d\tau}
&=\mathsf{Q}^{-1}\mathsf{A}\mathsf{Q}\widetilde{\mathbf{z}}_{\chi}
+\mathsf{Q}^{-1}\mathsf{B}\mathbf{u}_{\chi}\\
&=\mathsf{\Lambda}\widetilde{\mathbf{z}}_{\chi}
+\widetilde{\mathbf{u}}_{\chi}.
\end{aligned}
\label{eq:app_modal_ode}
\end{equation}
Each block therefore satisfies \cref{eq:prelim_modal_dynamics}, with transform
\begin{equation}
\widetilde{\mathbf{Z}}_{\chi,k}(s)
=\frac{\widetilde{\mathbf{z}}_{\chi,k}(0)+\widetilde{\mathbf{U}}_{\chi,k}(s)}{s-p_k}.
\label{eq:app_modal_laplace}
\end{equation}
At the implementation level, MoLaW directly parameterizes the effective modal forcing as $\widetilde{\mathbf{u}}_{\chi,k}=b_k\odot\mathbf{u}_{\chi,k}$, with $d_k=d_s$. This input parameterization is independent of the spectral decomposition of $\mathsf{A}$. For this parameterization,
\begin{equation}
\widetilde{\mathbf{Z}}_{\chi,k}(s)=\frac{\widetilde{\mathbf{z}}_{\chi,k}(0)+b_k\odot\mathbf{U}_{\chi,k}(s)}{s-p_k}.
\label{eq:app_channelwise_laplace}
\end{equation}
The implementation does not require constructing $\mathsf{Q}$ explicitly.

The state resolvent decomposes as
\begin{equation}
\begin{aligned}
(sI-\mathsf{A})^{-1}&=\mathsf{Q}(sI-\mathsf{\Lambda})^{-1}\mathsf{Q}^{-1},\\
(sI-\mathsf{\Lambda})^{-1}
&=\operatorname{blkdiag}_{k=1}^{K}\left(\frac{I_{d_k}}{s-p_k}\right).
\end{aligned}
\label{eq:app_resolvent_decomposition}
\end{equation}
Each $p_k$ is a pole of the state resolvent, although a particular input--output response may exhibit cancellation. The homogeneous response $e^{p_k\tau}=e^{-\lambda_k\tau}e^{i\omega_k\tau}$ decays because $\lambda_k>0$.

\paragraph{Oscillatory temporal weighting.}
For a scalar component of a mode, let $b_k$ and $c_k$ be fixed input and readout coefficients. The real-valued impulse response at elapsed propagation time $\delta\geq0$ is
\[
\begin{aligned}
\kappa_k(\delta)&=\operatorname{real}\!\left(c_k b_k e^{p_k\delta}\right)\\
&=e^{-\lambda_k\delta}\left(\alpha_k\cos(\omega_k\delta)-\beta_k\sin(\omega_k\delta)\right),
\end{aligned}
\]
where $c_kb_k=\alpha_k+i\beta_k$. For $\omega_k=0$, each mode has a fixed-sign exponential response. Nonzero $\omega_k$ permits sign changes over time within a mode. This describes the linear modal response, not the complete gated restoration network. For the sampled update with zero initial state, prescribed real inputs, and gating and spatial transport omitted, a scalar component of the modal state satisfies
\begin{equation}
z_{\ell,k}=\sum_{i=1}^{\ell}a_k^{\ell-i}\Phi_k b_k u_{i,k}.
\label{eq:supp_discrete_kernel_state}
\end{equation}
The contribution of an input $r$ propagation steps earlier to a linear real-valued readout therefore has weight
\begin{equation}
\kappa_k^{\mathrm{disc}}(r)=\operatorname{real}\!\left(c_k\Phi_k b_k a_k^r\right),\qquad r\geq0.
\label{eq:supp_discrete_kernel}
\end{equation}
Reading the updated state includes $r=0$, whereas the pre-write state used in recurrent propagation contains only earlier inputs, corresponding to $r\geq1$.

\subsection{Exact Sampled Transition}
\label{app:discretization}
Let $\tau_{\ell}=\ell\Delta$ with $\Delta>0$. Applying \cref{eq:app_matrix_variation_constants} to each modal block gives
\begin{equation}
\begin{aligned}
\widetilde{\mathbf{z}}_{\ell,k}
&=e^{p_k\Delta}\widetilde{\mathbf{z}}_{\ell-1,k}\\
&\quad+\int_0^{\Delta}e^{p_k(\Delta-\delta)}
\widetilde{\mathbf{u}}_{\chi,k}(\tau_{\ell-1}+\delta)\,d\delta.
\end{aligned}
\label{eq:app_exact_modal_transition}
\end{equation}
Under zero-order hold, $\widetilde{\mathbf{u}}_{\chi,k}(\tau_{\ell-1}+\delta)=\widetilde{\mathbf{u}}_{\ell,k}$ for $0\leq\delta<\Delta$. Factoring out this value gives
\begin{equation}
\Phi_k=\int_0^{\Delta}e^{p_k(\Delta-\delta)}\,d\delta
=\frac{e^{p_k\Delta}-1}{p_k}.
\label{eq:app_zoh_coefficient}
\end{equation}
Since $\lambda_k>0$, $p_k\neq0$. Together with $a_k=e^{p_k\Delta}$, this proves \cref{eq:prelim_discrete_dynamics} exactly for the held-input temporal system.

If the continuous forcing $\widetilde{\mathbf{u}}_{\chi,k}$ is $L_k$-Lipschitz in the infinity norm and its held value is sampled at either interval endpoint, the one-step error from the same initial state satisfies
\begin{equation}
\begin{aligned}
\|\boldsymbol{\varepsilon}_{\ell,k}\|_{\infty}
&\leq L_k\int_0^{\Delta}e^{-\lambda_k(\Delta-\delta)}
|\delta-\delta_{\ast}|\,d\delta\\
&\leq\frac{L_k\Delta^2}{2},\qquad\delta_{\ast}\in\{0,\Delta\}.
\end{aligned}
\label{eq:app_zoh_local_error}
\end{equation}
Here the held value is $\widetilde{\mathbf{u}}_{\chi,k}(\tau_{\ell-1}+\delta_{\ast})$. Subtracting the two forcing integrals proves the first inequality. The second follows from $e^{-\lambda_k(\Delta-\delta)}\leq1$. This bound concerns temporal input approximation, not optical-flow or interpolation error.

\subsection{Bounded Modal Memory}
\label{app:stability}
Let $r_k=|a_k|=e^{-\lambda_k\Delta}<1$ and assume
$U_k^{\max}:=\sup_{\ell\geq1}\|\widetilde{\mathbf{u}}_{\ell,k}\|_{\infty}<\infty$.
The norm is the maximum absolute value over components and, for spatial maps, positions. Taking norms in \cref{eq:prelim_discrete_dynamics} and unrolling gives
\begin{equation}
\begin{aligned}
\|\widetilde{\mathbf{z}}_{\ell,k}\|_{\infty}
&\leq r_k\|\widetilde{\mathbf{z}}_{\ell-1,k}\|_{\infty}
+|\Phi_k|U_k^{\max}\\
&\leq r_k^{\ell}\|\widetilde{\mathbf{z}}_{0,k}\|_{\infty}
+|\Phi_k|U_k^{\max}\frac{1- r_k^{\ell}}{1- r_k}.
\end{aligned}
\label{eq:app_stability_geometric}
\end{equation}
The integral representation of $\Phi_k$ also yields
\begin{equation}
|\Phi_k|\leq\int_0^{\Delta}e^{-\lambda_k(\Delta-\delta)}\,d\delta
=\frac{1- r_k}{\lambda_k}.
\label{eq:app_phi_upper_bound}
\end{equation}
Combining these inequalities proves
\begin{equation}
\|\widetilde{\mathbf{z}}_{\ell,k}\|_{\infty}\leq r_k^{\ell}\|\widetilde{\mathbf{z}}_{0,k}\|_{\infty}+\frac{U_k^{\max}}{\lambda_k}(1-r_k^{\ell}).
\label{eq:app_modal_bib_stability}
\end{equation}
Finite initial states and uniformly bounded forcing therefore give bounded modal memory, with
$\limsup_{\ell\to\infty}\|\widetilde{\mathbf{z}}_{\ell,k}\|_{\infty}\leq U_k^{\max}/\lambda_k$.
With zero forcing, every mode tends to zero. Since $\mathsf{Q}^{-1}\mathsf{B}$ and $\mathsf{Q}$ are fixed, bounded aligned inputs give bounded modal forcing, and
$\|\mathbf{z}_{\chi}(\tau_{\ell})\|_{\infty}\leq\|\mathsf{Q}\|_{\infty}\max_k\|\widetilde{\mathbf{z}}_{\ell,k}\|_{\infty}$.
This establishes boundedness in the original coordinates, without claiming contraction in that norm for a general eigenvector matrix.

\paragraph{Aligned and gated updates.}
Let $t_{\ell}$ be the frame visited at step $\ell$: $t_{\ell}=\ell$ in a forward pass and $t_{\ell}=T-\ell+1$ in a backward pass. For $\ell\geq2$, the spatial modal maps satisfy
\begin{equation}
\begin{aligned}
z_{t_{\ell},k}&=a_k\bigl[g_{t_{\ell}}\odot\mathcal{W}_{d_{t_{\ell}}}(z_{t_{\ell-1},k})\bigr]\\
&\quad+\Phi_k\bigl[b_k\odot(w_{t_{\ell},k}\odot\mathbf{u}_{t_{\ell},k})\bigr].
\end{aligned}
\label{eq:app_aligned_gated_update}
\end{equation}
Each pass starts with zero memory and $g_{t_1}=0$, as specified in the main paper. The first step uses the initialized memory, which is zero in MoLaW. Assume $g_t,w_{t,k}\in[0,1]$ pointwise, $\|\mathcal{W}_{d_t}(\mathbf{v})\|_{\infty}\leq\|\mathbf{v}\|_{\infty}$, and $\| b_k\odot\mathbf{u}_{t_{\ell},k}\|_{\infty}\leq U_k^{\max}$. These conditions give the first inequality in \cref{eq:app_stability_geometric}, so \cref{eq:app_modal_bib_stability} applies after $\ell$ steps in either direction. Bilinear interpolation is nonexpansive in this norm when its weights are nonnegative and sum to at most one, including boundary handling. This is a conditional bound on memory states. Gates and stable poles alone do not bound an arbitrary learned forcing.

\subsection{Wavelet Reconstruction}
\label{app:wavelet}
The detail residuals are predicted by the memory-conditioned reconstruction readout described in \cref{sec:wavelet_refinement}. The identities below concern linear wavelet synthesis and do not assume that the residual predictor is linear. Let $\mathcal{T}_{J}$ and $\mathcal{T}_{J}^{\mathrm{syn}}$ be the linear analysis and synthesis operators in \cref{sec:preliminaries}, with matched boundary handling and $\mathcal{T}_{J}^{\mathrm{syn}}\mathcal{T}_{J}=I$. Linearity yields
\begin{equation}
\begin{aligned}
\hat{Y}_t
&=\mathcal{T}_{J}^{\mathrm{syn}}\bigl(A_{t,J},\{W_{t,j,o}+R_{t,j,o}\}_{j,o}\bigr)\\
&=\mathcal{T}_{J}^{\mathrm{syn}}\mathcal{T}_{J}(Y_t^{\mathrm{base}})
+\mathcal{T}_{J}^{\mathrm{syn}}\bigl(0,\{R_{t,j,o}\}_{j,o}\bigr)\\
&=Y_t^{\mathrm{base}}+\mathcal{T}_{J}^{\mathrm{syn}}\bigl(0,\{R_{t,j,o}\}_{j,o}\bigr),
\end{aligned}
\label{eq:app_wavelet_linearity}
\end{equation}
which proves \cref{eq:prelim_wavelet_identity}. For Euclidean norms on flattened arrays,
\begin{equation}
\|\hat{Y}_t-Y_t^{\mathrm{base}}\|_2
\leq\|\mathcal{T}_{J}^{\mathrm{syn}}\|_{2\to2}
\left(\sum_{j,o}\|R_{t,j,o}\|_2^2\right)^{1/2}.
\label{eq:app_wavelet_operator_bound}
\end{equation}
This follows from the induced operator norm and also holds for biorthogonal wavelets. No orthonormality or energy-preservation assumption is needed.

\paragraph{Connection to residual supervision.}
Write $\mathcal{T}_{J}(Y_t)=(A_{t,J}^{\mathrm{gt}},\{W_{t,j,o}^{\mathrm{gt}}\}_{j,o})$. The training target $R_{t,j,o}^{\star}=W_{t,j,o}^{\mathrm{gt}}-\operatorname{sg}(W_{t,j,o})$ uses a stop-gradient operator that leaves forward values unchanged. Subtracting $Y_t=\mathcal{T}_{J}^{\mathrm{syn}}\mathcal{T}_{J}(Y_t)$ from \cref{eq:app_wavelet_linearity} gives, as an identity of forward values,
\[
\hat{Y}_t-Y_t=\mathcal{T}_{J}^{\mathrm{syn}}\!\left(
A_{t,J}-A_{t,J}^{\mathrm{gt}},
\{R_{t,j,o}-R_{t,j,o}^{\star}\}_{j,o}\right).
\]
Thus, exact detail-residual prediction leaves only the synthesized coarsest-block discrepancy. It does not by itself imply perfect restoration. This value identity does not equate the gradients of detached residual supervision and an undetached coefficient loss.

The coarsest block supplied to synthesis is fixed by construction. Recovering every edited coefficient upon reanalysis additionally requires $\mathcal{T}_{J}\mathcal{T}_{J}^{\mathrm{syn}}=I$ on the edited tuples. This holds for a square invertible transform but is stronger than perfect reconstruction for a redundant analysis operator. Without this additional condition, we do not claim that reanalysis preserves the coarsest coefficients.

\subsection{Conditional Interpretation of Pole Mixing}
\label{sec:supp_conditional_readout}
The modal states accumulate input-derived information through motion-aligned, gated temporal updates. \cref{sec:wavelet_refinement} maps these states to memory representations $V_{t,k}$ and combines them according to the reconstruction context of each wavelet subband. We interpret the normalized mixing step as a conditional expectation over source modes.

For a frame $t$ and subband $(j,o)$, define the complete readout context as
\[
\mathcal I_{t,j,o}=\left(\{V_{t,k}\}_{k=1}^{K}, L_{t,j,o}, e_{j,o}\right).
\]
The conditioning descriptor and mixing matrix are deterministic functions of this context. Since row-wise softmax ensures $\Pi_{t,j,o}[q,k]\geq0$ and $\sum_{k=1}^{K}\Pi_{t,j,o}[q,k]=1$, each row defines a categorical distribution over the source-mode index. For each output mixture $q$, introduce an auxiliary random index $I_q\in\{1,\ldots,K\}$ with
\begin{equation}
\Pr_\theta(I_q=k\mid\mathcal I_{t,j,o})=\Pi_{t,j,o}[q,k].
\label{eq:supp_conditional_pole_distribution}
\end{equation}
Conditioned on $\mathcal I_{t,j,o}$, the memory feature maps are fixed. Their componentwise expectation over $I_q$ is therefore
\begin{equation}
\begin{aligned}
\mathbb E_\theta\!\left[V_{t,I_q}\mid\mathcal I_{t,j,o}\right]&=\sum_{k=1}^{K}\Pi_{t,j,o}[q,k]V_{t,k}\\
&=\widetilde V_{t,j,o,q}.
\end{aligned}
\label{eq:supp_conditional_pole_expectation}
\end{equation}
Thus, each normalized mixture is a subband-conditioned expectation over representations of accumulated temporal evidence. The expectation is evaluated directly by the weighted sum, without sampling. The distribution is shared across spatial positions, while the memory feature maps retain their spatial variation.

This interpretation applies to the normalized mixing of $V_{t,k}$, which already includes state projection, pole-parameter embedding, and read gating. It is not an expectation over temporal inputs or stochastic forcing, nor a posterior estimate of the clean frame. The subsequent projection, local-feature fusion, and nonlinear refinement decode the mixtures into detail residuals without modifying the recurrent pole dynamics.

\section{Video Synthesis Protocol}
\label{sec:supp_video_synthesis}

\paragraph{Source videos and paired targets.} 
\cref{tab:dataset_composition} summarizes the source datasets and split sizes. For rain, haze, and snow, we use the dataset versions distributed with ViWS-Net~\cite{yang2023video}. For BVI-RLV~\cite{lin2024bvi}, we use the $10\%$ and $20\%$ illumination settings with their corresponding normal-light references. Each low-light sequence uses a single illumination setting. Each selected clip consists of a contiguous frame range from one source sequence at its native spatial resolution. We do not concatenate different videos, repeat frames, or extend clips through overlapping ranges. Training and testing are separated by BVI scene identity, RainMotion clean-reference prefix, and REVIDE base-scene identity. KITTI-snow retains its official split. RainMotion auxiliary \texttt{rs-*} images are excluded. 

\begin{table}[t]
    \centering
    \caption{Data sources and training/test split sizes.}
    \label{tab:dataset_composition}
    \small
    \setlength{\tabcolsep}{1pt}

    \begin{tabular*}{\columnwidth}{@{\extracolsep{\fill}}llrrrr@{}}
        \toprule
        & & \multicolumn{2}{c}{Training} & \multicolumn{2}{c}{Test} \\
        \cmidrule(lr){3-4} \cmidrule(lr){5-6}
        Setting & Source & Seqs. & Frames & Seqs. & Frames \\
        \midrule
        Low-light ($10\%$) & BVI-RLV~\cite{lin2024bvi} & 11 & 776 & 4 & 256 \\
        Low-light ($20\%$) & BVI-RLV~\cite{lin2024bvi} & 11 & 776 & 4 & 256 \\
        Rain & RainMotion~\cite{wang2022rethinking} & 38 & 1,655 & 13 & 514 \\
        Haze & REVIDE~\cite{zhang2021learning} & 37 & 1,449 & 10 & 521 \\
        Snow & KITTI-snow~\cite{yang2023video} & 32 & 1,552 & 11 & 529 \\
        \midrule
        \multicolumn{2}{@{}l}{Total} & 129 & 6,208 & 42 & 2,076 \\
        \bottomrule
    \end{tabular*}
\end{table}

\paragraph{Degradation composition.}
Let $X_t^{\mathrm{src}}$ denote a source adverse-condition frame and $Y_t$ its paired normal-light or clean target. Additional degradation operators are applied to $X_t^{\mathrm{src}}$, while $Y_t$ receives none of these added operators. The temporal progression of the source weather condition is retained.

Following the operator set of AverNet~\cite{zhao2024avernet}, we use Gaussian noise, Poisson noise, speckle noise, JPEG compression, codec compression, spatial blur, and resizing-induced blur. A random permutation $\pi$ of these seven operators is sampled once per sequence and retained for all frames. Let $X_t^{(m)}$ denote the intermediate image after the $m$-th operator, with $X_t^{(0)}=X_t^{\mathrm{src}}$ and $X_t=X_t^{(7)}$.

The synthesis schedule uses zero-based indices $r=0,\ldots,T-1$, corresponding to frame $t=r+1$ in the main paper. For operator $a\in\{1,\ldots,7\}$, let $\upsilon_a(r)\in[0,1]$ be its activation gate and $\boldsymbol{\vartheta}_a(r)$ its numerical parameters. With $a=\pi(m)$ and $r=t-1$, the gated update is
\begin{equation}
\begin{aligned}
X_t^{(m)}&=(1-\upsilon_a(r))X_t^{(m-1)}\\
&\quad+\upsilon_a(r)\mathcal D_a\bigl(X_t^{(m-1)};\boldsymbol{\vartheta}_a(r)\bigr).
\end{aligned}
\label{eq:supp_synthesis_composition}
\end{equation}
A zero gate bypasses the operator, while a unit gate applies its full sampled effect. Intermediate outputs are clipped to $[0,1]$. Multiple operators may be active simultaneously. Their number is not fixed.

\paragraph{Anchor sampling and smooth transitions.}
Regular anchors are placed at indices $0,6,12,\ldots$, and frame $T-1$ is appended when it is not already an anchor. At each regular anchor, every operator independently samples a binary activation state from $\mathrm{Bernoulli}(0.45)$ and numerical parameters from the distributions specified below.

Between neighboring anchors $r_0$ and $r_1$, activation gates and numerical parameters are interpolated using cubic smoothstep:
\begin{equation}
u=\frac{r-r_0}{r_1-r_0},\qquad s(u)=3u^2-2u^3.
\end{equation}
\begin{equation}
\begin{aligned}
\upsilon_a(r)&=(1-s(u))\upsilon_a(r_0)+s(u)\upsilon_a(r_1),\\
\boldsymbol{\vartheta}_a(r)&=(1-s(u))\boldsymbol{\vartheta}_a(r_0)+s(u)\boldsymbol{\vartheta}_a(r_1).
\end{aligned}
\end{equation}
This allows degradation types to fade in and out between anchors. The continuous interpolants have zero slope at each anchor, and numerical parameters remain within their sampling ranges because interpolation is a convex combination.

A final interval shorter than six frames receives special treatment. Its terminal gate copies the preceding anchor gate. For a newly sampled parameter candidate $\widetilde{\boldsymbol{\vartheta}}_a$, the terminal value is
\begin{equation}
\begin{aligned}
\boldsymbol{\vartheta}_a(T-1)&=\boldsymbol{\vartheta}_a(r_0)\\
&\quad+\frac{T-1-r_0}{6}\bigl(\widetilde{\boldsymbol{\vartheta}}_a-\boldsymbol{\vartheta}_a(r_0)\bigr).
\end{aligned}
\end{equation}
This limits parameter changes over a short terminal interval.

\paragraph{Noise operators.}
Gaussian and speckle noise sample $\sigma$ uniformly from $[10,15]$ in 8-bit intensity units. Given an intermediate frame $X^{\mathrm{int}}$, Gaussian noise produces $\mathrm{clip}(X^{\mathrm{int}}+\boldsymbol{\epsilon})$, and speckle noise produces $\mathrm{clip}(X^{\mathrm{int}}+X^{\mathrm{int}}\odot\boldsymbol{\epsilon})$. The entries of $\boldsymbol{\epsilon}$ are independently sampled from $\mathcal{N}(0,(\sigma/255)^2)$.

Poisson noise samples $\alpha$ uniformly from $[2,4]$ and uses a count scale $p=10^\alpha$. Its candidate is obtained by independently sampling $\mathrm{Poisson}(pX^{\mathrm{int}})/p$ for each pixel and channel, followed by clipping. Larger $\alpha$ therefore corresponds to weaker Poisson noise. Noise realizations are independently generated for each frame and operator, while $\sigma$, $\alpha$, and the gates follow their interpolated trajectories.

\paragraph{Compression operators.}
JPEG quality is sampled uniformly from $\{20,30,40\}$ at regular anchors. Its interpolated value is rounded to an integer before each encode--decode operation. Codec bitrate is sampled uniformly over integer values from $10{,}000$ to $100{,}000$ bits per second and is likewise rounded after interpolation. The encoder identifier is selected once per sequence from \texttt{libx264}, \texttt{h264}, and \texttt{mpeg4}.

Codec degradation uses a separate single-frame encode--decode round trip for each input frame, with YUV420p pixel format and a stream frame rate of $1$. It does not introduce multi-frame GOP prediction. Frames with odd spatial dimensions are padded by replicating their boundary pixels to obtain even dimensions, and the decoded result is cropped back to the original size.

\paragraph{Spatial blur and resizing.}
The blur family is selected once per sequence from isotropic Gaussian, anisotropic Gaussian, isotropic generalized Gaussian, anisotropic generalized Gaussian, isotropic plateau, and anisotropic plateau kernels, with probabilities $0.45$, $0.25$, $0.12$, $0.03$, $0.12$, and $0.03$, respectively. Kernel size is selected uniformly from $\{3,5,7\}$ and remains fixed. Anisotropic kernel orientation is sampled uniformly from $[-\pi,\pi]$ and is also fixed within the sequence.

Blur standard deviations are sampled uniformly from $[0.2,3]$ pixels at each regular anchor. Isotropic kernels share the same standard deviation along both axes. For generalized-Gaussian and plateau kernels, the shape parameter $\beta$ is sampled with equal probability from $\mathcal{U}(0.5,1)$ or $\mathcal{U}(1,8)$, and is subsequently interpolated. Kernels are normalized to unit sum before convolution.

Resizing selects upsampling, downsampling, or unchanged scale at each regular anchor with probabilities $0.3$, $0.4$, and $0.3$, respectively. Upsampling scales are drawn uniformly from $[1,2]$, downsampling scales from $[0.5,1]$, and unchanged scale is $1$. The resulting scale values are smoothly interpolated. The initial interpolation mode is selected once per sequence from area, bilinear, and bicubic interpolation. Every resized frame is returned to its original dimensions using bicubic interpolation.

\paragraph{Image preparation and storage.}
Before rendering, existing JPEG source frames are copied directly. Frames in other formats are converted to JPEG with quality $95$ and no chroma subsampling. The renderer decodes these observations into FP32 RGB values in $[0,1]$. Synthesized observations are saved as JPEG frames using the OpenCV writer's default quality of $95$. Targets follow the same source-format conversion policy but receive no additional synthetic degradations. Thus, ``unmodified targets'' refers to the absence of added degradation, not to byte-identical preservation of non-JPEG source files.

The interpolation smooths the controlling parameter and gate trajectories, not the original weather process or the stochastic noise texture. Furthermore, JPEG quality rounding, spatial-size quantization, and codec behavior can introduce discrete image changes. We therefore describe the protocol as smoothly time-varying degradation synthesis, rather than claiming that the resulting videos are entirely flicker-free.

\section{Training Objective and Implementation Details}
\label{sec:supp_training}

\subsection{Training Setup}
We use $96$ feature channels and $K=8$ Laplace poles. We train for $150k$ iterations on four NVIDIA GH200 GPUs with four clips per GPU, giving a global batch size of $16$. Each clip contains $12$ consecutive frames with a shared $256\times256$ crop. We use a $J=3$ \texttt{bior4.4} wavelet decomposition, yielding a $32\times32$ coarsest approximation block for these crops. SPyNet~\cite{ranjan2017optical} is initialized from Sintel-pretrained weights, while the remaining restoration network is trained from scratch.

\subsection{Training Objective} 
\label{sec:supp_training_objective}
Let $n$ denote the training iteration, and let $\widehat{\mathbf{Y}}$ and $\mathbf{Y}$ denote the restored and reference clips. We optimize
\begin{equation}
\begin{aligned}
\mathcal L^{(n)}&=\mathcal L_{\mathrm{rec}}+0.05\mathcal L_{\mathrm{ssim}}+0.1\mathcal L_{\mathrm{wave}}^{(n)}\\
&\quad+\mu_{\mathrm{flow}}(n)\mathcal L_{\mathrm{flow}}+10^{-3}\mathcal L_{\mathrm{sep}},\\
\mu_{\mathrm{flow}}(n)&=0.02\operatorname{clip}\left(\frac{n-5001}{999},0,1\right).
\end{aligned}
\label{eq:supp_training_total}
\end{equation}
Here, $\operatorname{clip}(x,a,b)=\min\{b,\max\{a,x\}\}$. The flow-supervision coefficient remains zero through iteration $5001$ and increases linearly to $0.02$ at iteration $6000$. Each loss term is defined below.

\paragraph{Image reconstruction losses.} 
For a tensor $E$ containing $|E|$ scalar entries, define the mean Charbonnier penalty as 
\begin{equation}
\mathcal C_{\epsilon_{\mathrm{ch}}}(E)=\frac{1}{|E|}\sum_i\sqrt{E_i^2+\epsilon_{\mathrm{ch}}^2},\qquad\epsilon_{\mathrm{ch}}=10^{-6}.
\label{eq:supp_charbonnier}
\end{equation}
The reconstruction loss is $\mathcal{L}_{\mathrm{rec}}=\mathcal{C}_{\epsilon_{\mathrm{ch}}}(\widehat{\mathbf{Y}}-\mathbf{Y})$, averaged over the batch, frames, RGB channels, and spatial positions. For the SSIM loss, let $\mu_x$, $v_x$, and $c_{xy}$ denote the local mean, variance, and covariance computed using an $11\times11$ uniform window with reflection padding. Variances are clamped below at zero. We use 
\begin{equation}
\begin{aligned}
N_S(x,y)&=(2\mu_x\mu_y+C_1)(2c_{xy}+C_2),\\
D_S(x,y)&=(\mu_x^2+\mu_y^2+C_1)(v_x+v_y+C_2),\\
S(x,y)&=\frac{N_S(x,y)}{\max\{D_S(x,y),10^{-12}\}},\\
\mathcal L_{\mathrm{ssim}}&=\operatorname{mean}\bigl[1-\operatorname{clip}\bigl(S(\widehat{\mathbf Y},\mathbf Y),-1,1\bigr)\bigr].
\end{aligned}
\label{eq:supp_ssim_loss}
\end{equation}
where $C_1=0.01^2$ and $C_2=0.03^2$. Local statistics are computed independently for each RGB channel, and the loss is averaged over all entries.

\paragraph{Wavelet residual supervision.} 
Let $W^{\mathrm{gt}}_{t,j,o}$ denote the detail coefficients obtained by applying the same wavelet analysis transform to the reference frame $Y_t$. Using the base-frame coefficients $W_{t,j,o}$, we define the residual target as 
\begin{equation}
R^\star_{t,j,o}=W^{\mathrm{gt}}_{t,j,o}-\operatorname{sg}(W_{t,j,o}),\label{eq:supp_wavelet_target}
\end{equation} 
where $\operatorname{sg}$ stops gradients through the base coefficients in the target. Let $R_{j,o}$ and $R^\star_{j,o}$ stack the corresponding residual maps over the batch and temporal dimensions. The wavelet loss is 
\begin{equation}
\mathcal L_{\mathrm{wave}}^{(n)}=\frac{1}{3J}\sum_{j=1}^{J}\sum_{o\in\{\mathrm{LH},\mathrm{HL},\mathrm{HH}\}}\alpha_{j,o}^{(n)}\mathcal C_{\epsilon_{\mathrm{ch}}}(R_{j,o}-R^\star_{j,o}).
\label{eq:supp_wavelet_loss}
\end{equation}
Each subband loss is averaged over its own entries before averaging across the $3J$ subbands.

\paragraph{Adaptive subband weights.} 
At iteration $n$, we compute the mean absolute target residual $e^{(n)}_{j,o}=\operatorname{mean}|R^{\star(n)}_{j,o}|$ and average this statistic across training workers. Its running estimate is initialized by $E^{(1)}_{j,o}=e^{(1)}_{j,o}$ and updated as 
\begin{equation}
E^{(n)}_{j,o}=0.99E^{(n-1)}_{j,o}+0.01e^{(n)}_{j,o},\qquad n>1.\label{eq:supp_subband_ema}
\end{equation} 
The weights are then computed using the updated estimates as 
\begin{equation}
\begin{aligned}
    \overline{E}^{(n)}&=\frac{1}{3J}\sum_{j,o}E^{(n)}_{j,o},\\\alpha^{(n)}_{j,o}&=\operatorname{clip}\left(\frac{\overline{E}^{(n)}}{\max\{E^{(n)}_{j,o},10^{-4}\}},0.25,4\right).
\end{aligned}\label{eq:supp_subband_weights}
\end{equation} 
This weighting increases the contribution of subbands with smaller residual magnitudes. The running statistics and weights are computed without gradients, and the clipped weights are used directly without further normalization.

\paragraph{Flow supervision from reference videos.} 
A separate frozen SPyNet initialized from Sintel-pretrained weights estimates flows from the reference frames after bicubic resizing to quarter resolution with \texttt{align\_corners=False}. For each neighboring pair $(Y_t,Y_{t+1})$, it produces flows in both directions, denoted by $d^{\star,+}$ and $d^{\star,-}$. The corresponding flows predicted from the degraded inputs are denoted by $d^{+}$ and $d^{-}$. For either direction, let $d^{\star,\mathrm{rev}}$ denote the opposite teacher flow and define $\widetilde{d}^{\star,\mathrm{rev}}=\mathcal{W}_{d^{\star}}(d^{\star,\mathrm{rev}})$ and $v^\star=\operatorname{clip}(\mathcal{W}_{d^{\star}}(\mathbf{1}),0,1)$. The teacher reliability map is 
\begin{equation}
\begin{aligned}
E_{\mathrm{fb}}^\star&=\|d^\star+\widetilde d^{\star,\mathrm{rev}}\|_2^2,\\
C_{\mathrm{fb}}^\star&=0.01\bigl(\|d^\star\|_2^2+\|\widetilde d^{\star,\mathrm{rev}}\|_2^2\bigr)+0.5,\\
M^\star&=v^\star\exp(-E_{\mathrm{fb}}^\star/C_{\mathrm{fb}}^\star).
\end{aligned}
\label{eq:supp_teacher_reliability}
\end{equation} 
Warping uses bilinear interpolation with zero padding, and the teacher flows and reliability maps are detached. For a flow grid of size $h\times w$, let $\mathbf{s}_{\mathrm{grid}}=(\max\{w-1,1\},\max\{h-1,1\})$. We compute 
\begin{equation}
\begin{aligned}
e_i^\delta&=\sqrt{\|(d_i^\delta-d_i^{\star,\delta})\oslash\mathbf{s}_{\mathrm{grid}}\|_2^2+\epsilon_{\mathrm{ch}}^2},\\
\mathcal L_{\mathrm{flow}}&=\frac12\sum_{\delta\in\{+,-\}}\frac{\sum_i M_i^{\star,\delta}e_i^\delta}{\max\{\sum_i M_i^{\star,\delta},1\}}.
\end{aligned}
\label{eq:supp_flow_loss}
\end{equation}
where $\oslash$ denotes componentwise division and $i$ indexes batch items, neighboring frame pairs, and spatial positions. Reference videos are used for this supervision during training.

\paragraph{Pole-separation regularization.} 
To discourage poles from concentrating at similar decay rates and frequencies, define $\ell_{\min}=\min_k\log\lambda_k$ and $\ell_{\max}=\max_k\log\lambda_k$, and construct 
\begin{equation}
\boldsymbol{\zeta}_k=\left[\frac{\log\lambda_k-\ell_{\min}}{\max\{\ell_{\max}-\ell_{\min},10^{-6}\}},\frac{\omega_k}{\pi}\right].
\label{eq:supp_pole_coordinates}
\end{equation}
We penalize nearby pole pairs using 
\begin{equation}
\mathcal L_{\mathrm{sep}}=\frac{2}{K(K-1)}\sum_{k<l}\exp\left(-\frac{\|\boldsymbol{\zeta}_k-\boldsymbol{\zeta}_l\|_2^2}{0.01}\right).
\label{eq:supp_pole_separation}
\end{equation}
Gradients through this regularizer update the pole parameters. For the single-pole variant ($K=1$), the pairwise pole-separation term is defined as $\mathcal{L}_{\mathrm{sep}}=0$.

\begin{figure*}[htbp]
    \centering
    \includegraphics[width=\textwidth]{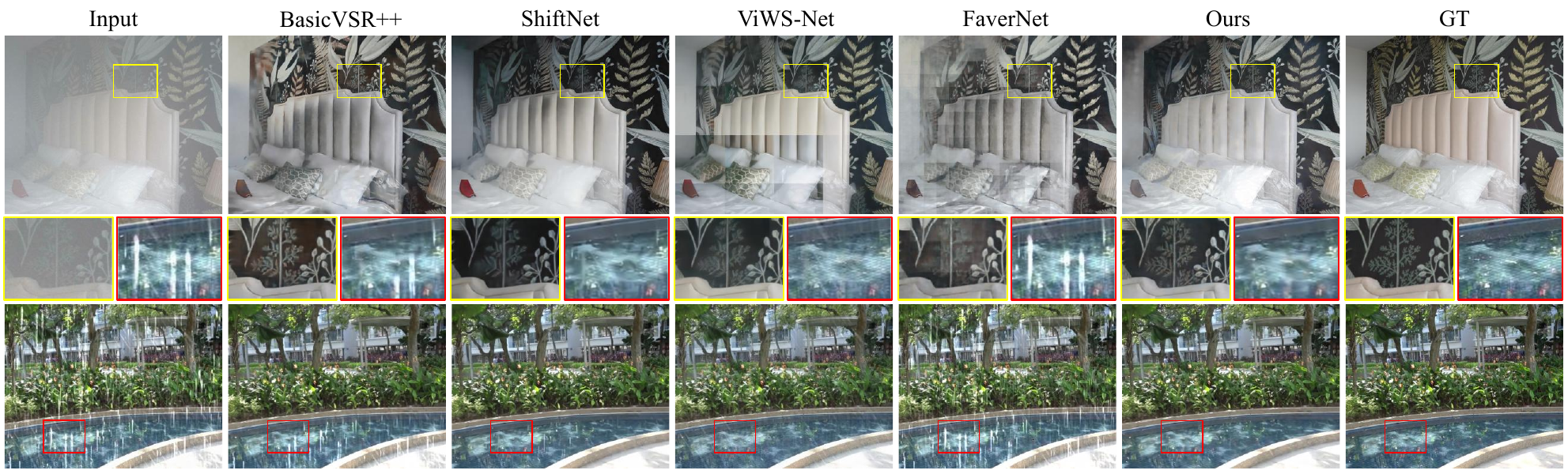}
    \caption{Qualitative comparisons on haze and rain examples from our constructed test set. The top and bottom rows show the haze and rain scenes, respectively. The middle row presents enlarged crops of the regions marked in yellow for haze and red for rain, highlighting background details and residual rain artifacts.}
    \label{fig:qualitative_comparison_app}
\end{figure*}

\subsection{Optimization and Implementation} 
We implement MoLaW in PyTorch~\cite{paszke2019pytorch}. Input and reference frames are normalized to $[0,1]$. Within each clip, the same spatial crop and geometric augmentations are applied to all input frames and their paired targets. Adam uses $(\beta_1,\beta_2)=(0.9,0.999)$ with zero weight decay. The four coarser SPyNet pyramid modules are frozen. The two finest modules are updated after the first $5000$ iterations, with an initial learning rate of $2.5\times10^{-5}$. The remaining trainable parameters use an initial learning rate of $10^{-4}$. Cosine decay is applied to both parameter groups with a minimum learning rate of $10^{-7}$. Gradients are clipped to a global $\ell_2$ norm of $1.0$. We maintain an exponential moving average of the model parameters with decay $0.999$ and use these averaged parameters for evaluation.

\paragraph{Memory inputs and gate prediction.} 
Memory states are stored on a quarter-resolution feature grid. A learned $1\times1$ convolution maps $[f_t, v_t,f_t- s_t]$ to the modal input features. Gate logits use current and aligned features, warped-state magnitudes, state--input similarities, and reliability maps. A frame-level vector obtained by spatial pooling and temporal convolution of input-derived features supplies additive biases before sigmoid activation. Read gates use independent sigmoids and are not normalized across modes, unlike the row-normalized mixing weights $\Pi_{t,j,o}$.

\subsection{Temporal Metrics}
\label{sec:supp_metrics}

We evaluate adjacent frame pairs at the native resolution without resizing or border cropping. Restored frames are clipped to $[0,1]$, quantized by rounding to 8-bit RGB, and saved as PNG files. Let $\hat Y_t^{\mathrm q}$ denote these frames after decoding to FP32 RGB in $[0,1]$. Reference frames $Y_t$ are decoded from their original files into the same range.

\paragraph{Warping error.} For WE~\cite{lai2018learning}, a separate frozen SPyNet~\cite{ranjan2017optical} estimates flow $d_t^{\mathrm f}$ from $Y_t$ to $Y_{t+1}$ and $d_t^{\mathrm b}$ in the opposite direction. All methods use the same \texttt{spynet\_sintel\_final-3d2a1287.pth} checkpoint. We define $\mathcal{W}_d(I)(\mathbf r)=I(\mathbf r+d(\mathbf r))$, so $d_t^{\mathrm f}$ samples frame $t+1$ on the frame-$t$ grid. Warping uses bilinear interpolation with \texttt{align\_corners=True} and \texttt{padding\_mode='border'}.

Let $\widetilde d_t^{\mathrm b}=\mathcal{W}_{d_t^{\mathrm f}}(d_t^{\mathrm b})$. The binary mask $M_t(\mathbf r)$ is one when $\mathbf r+d_t^{\mathrm f}(\mathbf r)$ lies inside $[0,W-1]\times[0,H-1]$ and satisfies the following consistency condition, evaluated pointwise:
\begin{equation}
\|d_t^{\mathrm f}+\widetilde d_t^{\mathrm b}\|_2^2 \leq 0.01\left(\|d_t^{\mathrm f}\|_2^2+\|\widetilde d_t^{\mathrm b}\|_2^2\right)+0.5.
\label{eq:supp_we_mask}
\end{equation}
The pairwise error is
\begin{equation}
\begin{aligned}
\delta_t&=\mathcal{W}_{d_t^{\mathrm f}}(\hat Y_{t+1}^{\mathrm q})-\hat Y_t^{\mathrm q},\\
\mathrm{WE}_t&=\frac{\sum_{\mathbf r}M_t(\mathbf r)\|\delta_t(\mathbf r)\|_2^2}{\sum_{\mathbf r}M_t(\mathbf r)}.
\end{aligned}
\label{eq:supp_we}
\end{equation}
The squared norm sums RGB errors, while the denominator counts valid pixels without an additional division by three. Each pair contributes one error on the frame-$t$ grid. The reference video warping error is not subtracted.

\paragraph{Temporal LPIPS.} We compute tLPIPS~\cite{chu2020learning} using calibrated AlexNet LPIPS v0.1~\cite{zhang2018unreasonable} from \texttt{pyiqa} version \texttt{0.1.15.post2} in evaluation mode. The metric receives RGB inputs in $[0,1]$ and computes
\begin{equation}
\begin{aligned}
d_t^{\mathrm{pred}}&=\operatorname{LPIPS}(\hat Y_t^{\mathrm q},\hat Y_{t+1}^{\mathrm q}),\\
d_t^{\mathrm{ref}}&=\operatorname{LPIPS}(Y_t,Y_{t+1}),\\
\mathrm{tLPIPS}_t&=\left|d_t^{\mathrm{pred}}-d_t^{\mathrm{ref}}\right|.
\end{aligned}
\label{eq:supp_tlpips}
\end{equation}
The absolute difference between the two scalar distances is computed for each pair before averaging. No optical flow or mask is used.

\paragraph{Aggregation.} For either metric, we average the adjacent pairs within each video and then average videos equally:
\begin{equation}
\overline m=\frac{1}{N}\sum_{v=1}^{N}\left(\frac{1}{T_v-1}\sum_{t=1}^{T_v-1}m_{v,t}\right).
\label{eq:supp_temporal_aggregation}
\end{equation}
The test set contains $N=42$ videos, $2{,}076$ frames, and $2{,}034$ adjacent pairs. Pairs never cross video boundaries.

\begin{table}[!thbp]
\centering
\small
\setlength{\tabcolsep}{2.5pt}
\caption{VideoLQ results on all $50$ videos, including \texttt{Input\_\_023}. Red, orange, and yellow indicate the best, second-best, and third-best results among the listed methods.}
\label{tab:supp_videolq_all}

\begin{tabular}{lcccc}
\toprule
\multicolumn{5}{c}{\textbf{VideoLQ}} \\
\cmidrule(lr){1-5}

Method
& NIQE$\downarrow$
& MUSIQ$\uparrow$
& CLIP-IQA$\uparrow$
& DOVER$\uparrow$ \\
\midrule

WDiffusion~\cite{ozdenizci2023restoring}
& 4.4600
& \cellcolor{y}59.3769
& \cellcolor{o}0.3519
& 0.4197 \\

TransWeather~\cite{valanarasu2022transweather}
& 5.0752
& 58.6705
& 0.3115
& 0.4046 \\

AirNet~\cite{li2022all}
& \cellcolor{r}3.8555
& 39.5909
& 0.1446
& 0.1147 \\

PromptIR~\cite{potlapalli2023promptir}
& 5.1260
& 57.5361
& 0.2922
& 0.3934 \\
\midrule

ShiftNet~\cite{li2023simple}
& 5.2172
& \cellcolor{o}60.3184
& 0.3243
& \cellcolor{r}0.4427 \\

RVRT~\cite{liang2022recurrent}
& \cellcolor{o}4.0901
& 57.4277
& 0.2809
& 0.3533 \\

VRT~\cite{liang2024vrt}
& 4.8004
& 59.1757
& 0.2812
& 0.3973 \\
\midrule

ViWS-Net~\cite{yang2023video}
& 4.9933
& 59.0698
& \cellcolor{y}0.3400
& \cellcolor{y}0.4220 \\

FaverNet~\cite{zhao2026favernet}
& \cellcolor{y}4.3035
& 59.3300
& 0.3172
& 0.3810 \\
\midrule

\textbf{Ours}
& 4.8482
& \cellcolor{r}60.9892
& \cellcolor{r}0.3694
& \cellcolor{o}0.4266 \\

\bottomrule
\end{tabular}
\end{table}

\begin{table*}[tbhp]
\centering
\caption{Quantitative comparisons on DAVIS-test and Set8 following the evaluation protocol of AverNet~\cite{zhao2024avernet} and FaverNet~\cite{zhao2026favernet}. Here, $t$ denotes the degradation change interval in frames. Red, orange, and yellow indicate the best, second best and third best, respectively. Baseline results are taken from FaverNet.}
\label{tab:davis_set8}
\small
\setlength{\tabcolsep}{3pt}
\renewcommand{\arraystretch}{1.1}
\begin{tabular*}{\textwidth}{@{\extracolsep{\fill}}l|cc|cc|cc|cc|cc|cc@{}}
\toprule
\multicolumn{1}{c|}{\multirow{3}{*}{Method}} & \multicolumn{6}{c|}{DAVIS-test} & \multicolumn{6}{c}{Set8} \\
\cmidrule{2-13}
& \multicolumn{2}{c|}{$t=6$} & \multicolumn{2}{c|}{$t=12$} & \multicolumn{2}{c|}{$t=24$} & \multicolumn{2}{c|}{$t=6$} & \multicolumn{2}{c|}{$t=12$} & \multicolumn{2}{c}{$t=24$} \\
\cmidrule{2-13}
& PSNR & SSIM & PSNR & SSIM & PSNR & SSIM & PSNR & SSIM & PSNR & SSIM & PSNR & SSIM \\
\midrule
WDiffusion~\cite{ozdenizci2023restoring} & 31.74 & 0.8768 & 31.79 & 0.8784 & 31.92 & 0.8809 & 30.31 & 0.8784 & 30.02 & 0.8716 & 30.82 & 0.8746 \\
TransWeather~\cite{valanarasu2022transweather} & 31.11 & 0.8694 & 31.13 & 0.8699 & 31.26 & 0.8741 & 29.24 & 0.8662 & 28.95 & 0.8565 & 29.15 & 0.8632 \\
AirNet~\cite{li2022all} & 32.46 & 0.8873 & 32.46 & 0.8887 & 32.75 & 0.8928 & 30.71 & 0.8874 & 30.40 & 0.8806 & 31.16 & 0.8825 \\
PromptIR~\cite{potlapalli2023promptir} & 32.18 & 0.8843 & 32.19 & 0.8867 & 32.45 & 0.8900 & 30.79 & 0.8903 & 30.43 & 0.8821 & 31.19 & 0.8847 \\
\midrule
EDVR~\cite{wang2019edvr} & 28.70 & 0.7224 & 28.37 & 0.6991 & 29.07 & 0.7289 & 26.75 & 0.7259 & 26.94 & 0.7382 & 28.71 & 0.7675 \\
BasicVSR++~\cite{chan2022basicvsr++} & 33.22 & 0.9204 & 33.07 & 0.9180 & 33.32 & 0.9210 & 30.90 & 0.9048 & 30.52 & 0.8965 & 31.35 & 0.9011 \\
ShiftNet~\cite{li2023simple} & 33.09 & 0.9096 & 33.10 & 0.9113 & 33.34 & 0.9133 & 31.15 & 0.9027 & 30.82 & 0.8947 & 31.88 & 0.9000 \\
RVRT~\cite{liang2022recurrent} & 33.99 & 0.9314 & 33.98 & 0.9311 & 34.10 & 0.9315 & 31.73 & 0.9192 & 31.39 & 0.9113 & \cellcolor{o}32.47 & 0.9178 \\
AverNet~\cite{zhao2024avernet} & \cellcolor{y}34.07 & \cellcolor{y}0.9333 & \cellcolor{y}34.09 & \cellcolor{y}0.9339 & \cellcolor{y}34.28 & \cellcolor{y}0.9356 & \cellcolor{o}31.73 & \cellcolor{o}0.9219 & \cellcolor{y}31.47 & \cellcolor{y}0.9145 & \cellcolor{y}32.45 & \cellcolor{y}0.9189 \\
FaverNet~\cite{zhao2026favernet} & \cellcolor{o}34.60 & \cellcolor{o}0.9354 & \cellcolor{r}34.64 & \cellcolor{o}0.9356 & \cellcolor{r}34.68 & \cellcolor{o}0.9366 & \cellcolor{r}31.82 & \cellcolor{y}0.9214 & \cellcolor{r}31.60 & \cellcolor{o}0.9166 & \cellcolor{r}33.24 & \cellcolor{r}0.9271 \\
\midrule
Ours & \cellcolor{r}34.62 & \cellcolor{r}0.9376 & \cellcolor{o}34.53 & \cellcolor{r}0.9378 & \cellcolor{o}34.56 & \cellcolor{r}0.9384 & \cellcolor{y}31.48 & \cellcolor{r}0.9224 & \cellcolor{o}31.48 & \cellcolor{r}0.9189 & 32.19 & \cellcolor{o}0.9257 \\
\bottomrule
\end{tabular*}
\end{table*}

\subsection{Ablation Configurations}
\label{sec:supp_ablation_configs}

We provide implementation details for the variants in \cref{tab:ablation_components}. All variants follow the training setup and loss weights in \cref{sec:supp_training}, omitting losses associated with removed components. Full, E, and F contain $17{,}578{,}146$, $17{,}579{,}847$, and $17{,}577{,}985$ trainable parameters, respectively.

\paragraph{A: removing MLM and WR.} The model retains optical flow, deformable alignment, both rounds of bidirectional propagation, and the RGB backbone decoder. Propagation directly uses the deformably aligned features without pole states or memory fusion. The reliability maps supplied to directional attention are set to one. The output is $\hat Y_t=Y_t^{\mathrm{base}}$.

\paragraph{B: removing MLM.} MLM and its readouts are removed, while WR is retained. Propagation and attention reliability follow A. Each wavelet expert is conditioned on the local guide plus an encoding of the preview subband coefficients and their differences from the degraded input coefficients. These preview coefficients come from the intermediate RGB estimate after the first bidirectional propagation round. Predicted corrections are added to the base detail coefficients, while the coarsest approximation is preserved.

\paragraph{C: removing WR.} Pole memory, its propagation readouts, and branch fusion are retained. We remove WR and the modules used only to condition its reconstruction, including the fusion of directional states for the reconstruction head. Both rounds of feature propagation remain active. The backbone directly produces $\hat Y_t=Y_t^{\mathrm{base}}$.

\paragraph{D: fixing $\omega_k=0$.} All frequencies are fixed to $\omega_k=0$, and their trainable parameters are removed. The decay rates remain learnable, and both real and imaginary state channels are retained. With $\Delta=1$, the coefficients become $a_k=e^{-\lambda_k}$ and $\Phi_k=(1-e^{-\lambda_k})/\lambda_k$. The recurrence has no phase rotation, while both state components can still receive inputs. The frequency coordinates in the pole separation regularizer are also zero.

\paragraph{E: multiscale RGB CNN.} WR is replaced by a CNN operating at $1/8$, $1/4$, and $1/2$ resolution, while pole memory and its reconstruction conditioning are retained. Average pooling is applied to $X_t$ and $\operatorname{sg}(Y_t^{\mathrm{base}})$. At each scale, their concatenation with the base minus input difference, its absolute value, and a degradation context of $16$ channels gives $28$ input channels. A $3\times3$ convolution maps these inputs to $111$ channels, followed by SiLU and $2$, $4$, or $2$ residual blocks from coarse to fine. Features from the preceding scale are bilinearly upsampled and added. The three conditioning branches retained from WR each fuse the shared RGB guide with pole features. Their outputs are averaged to form a spatial conditioning feature with $32$ channels. This condition and the frame and video tokens provide channelwise scaling and bias. A $3\times3$ convolution from $111$ to $12$ channels followed by $2\times$ pixel shuffle predicts $R_t^{\mathrm{rgb}}$, giving $\hat Y_t=Y_t^{\mathrm{base}}+R_t^{\mathrm{rgb}}$. The output convolution is initialized to zero. No wavelet transform is used during training or inference.

\begin{table*}[tbhp]
\centering
\caption{Temporal consistency across the low-light, haze, rain, and snow subsets of our constructed test set. WE is reported in units of $10^{-2}$ and tLPIPS in units of $10^{-1}$. Each clip is weighted equally within its subset. Red, orange, and yellow mark the best, second-best, and third-best results in each column, respectively.}
\label{tab:supp_weather_temporal_by_subset}
\small
\setlength{\tabcolsep}{3pt}
\begin{tabular}{@{}l|cc|cc|cc|cc@{}}
\toprule
\multirow{2}{*}{Method} & \multicolumn{2}{c|}{Low-light} & \multicolumn{2}{c|}{Haze} & \multicolumn{2}{c|}{Rain} & \multicolumn{2}{c}{Snow} \\
\cmidrule(lr){2-3}\cmidrule(lr){4-5}\cmidrule(lr){6-7}\cmidrule(lr){8-9}
 & WE$\downarrow$ & tLPIPS$\downarrow$ & WE$\downarrow$ & tLPIPS$\downarrow$ & WE$\downarrow$ & tLPIPS$\downarrow$ & WE$\downarrow$ & tLPIPS$\downarrow$ \\
\midrule
WDiffusion~\cite{ozdenizci2023restoring} & 1.2904 & 1.3100 & 2.9322 & 1.4373 & 1.7836 & 1.0519 & 2.5023 & 0.5705 \\
TransWeather~\cite{valanarasu2022transweather} & 0.1490 & 0.3706 & \cellcolor{o}0.3598 & 0.7598 & 0.8270 & 0.6829 & 1.6132 & 0.5105 \\
AirNet~\cite{li2022all} & 8.4930 & 2.3285 & 1.7828 & 1.0739 & 5.5923 & 2.0366 & 7.7788 & 1.4731 \\
PromptIR~\cite{potlapalli2023promptir} & 0.3007 & 0.7479 & \cellcolor{r}0.2422 & 1.0135 & 1.3510 & 0.9309 & 2.7182 & 0.8374 \\
\midrule
BasicVSR++~\cite{chan2022basicvsr++} & \cellcolor{y}0.1220 & 0.2629 & 0.6704 & \cellcolor{r}0.5336 & \cellcolor{y}0.5041 & 0.3278 & \cellcolor{o}1.2031 & 0.3354 \\
ShiftNet~\cite{li2023simple} & 0.2829 & \cellcolor{y}0.2029 & \cellcolor{y}0.3928 & 0.7393 & \cellcolor{r}0.2698 & \cellcolor{r}0.1817 & 1.6391 & 0.3028 \\
RVRT~\cite{liang2022recurrent} & 0.8234 & 1.1972 & 0.9789 & 1.0683 & 5.0206 & 1.6017 & 6.5416 & 1.4338 \\
VRT~\cite{liang2024vrt} & 0.1646 & 0.2637 & 0.8434 & \cellcolor{y}0.6123 & 0.7550 & 0.4906 & 1.5734 & \cellcolor{y}0.2417 \\
\midrule
ViWS-Net~\cite{yang2023video} & \cellcolor{o}0.0950 & \cellcolor{r}0.0914 & 0.5957 & 0.6212 & 0.5624 & \cellcolor{o}0.2948 & \cellcolor{y}1.2154 & \cellcolor{o}0.2180 \\
AverNet~\cite{zhao2024avernet} & 0.3783 & 0.8151 & 0.8219 & 0.7902 & 1.5350 & 1.2064 & 14.6568 & 1.5882 \\
FaverNet~\cite{zhao2026favernet} & 0.4790 & 0.8949 & 0.9880 & 0.7791 & 2.1599 & 1.3506 & 2.8937 & 1.2452 \\
\midrule
\textbf{Ours} & \cellcolor{r}0.0570 & \cellcolor{o}0.1255 & 0.4138 & \cellcolor{o}0.6013 & \cellcolor{o}0.3499 & \cellcolor{y}0.3010 & \cellcolor{r}0.9902 & \cellcolor{r}0.1334 \\
\bottomrule
\end{tabular}
\end{table*}

\paragraph{F: ConvGRU control.} Four independent real ConvGRUs~\cite{ballas2015delving}, each with $45$ hidden channels, replace MLM and its reconstruction readout. The memory inputs and learnable branch fusion coefficients are retained. Each hidden state starts from zero and is warped and multiplied by the reliability support before updating. Propagation reads the updated state through group normalization with one group and a $1\times1$ projection, followed by support masking. For reconstruction, the forward and backward states from the second propagation round are individually detached before fusion by directional attention. The fused state and local guide are separately projected to $32$ channels, with scale and orientation embeddings added to the guide. Their concatenation passes through a $3\times3$ convolution from $64$ to $31$ channels, SiLU, and a $1\times1$ convolution from $31$ to $32$ channels. The result is resized to each scale to condition the retained wavelet experts.

\section{Additional Results}
\label{sec:supp_additional_results}
The file \texttt{suppl\_video.pptx} contains video comparisons of restoration results.

\subsection{Full-set VideoLQ Evaluation}
\label{sec:supp_videolq_full}
The VideoLQ results in the main paper use a common subset of $49$ videos, excluding \texttt{Input\_\_023} for every method because BasicVSR++ and AverNet exhibit numerical overflow on that video. \cref{tab:supp_videolq_all} reports results on all $50$ videos for methods with complete outputs. BasicVSR++ and AverNet are omitted from this full-set comparison. Among the listed methods, MoLaW achieves the highest MUSIQ and CLIP-IQA, ShiftNet the highest DOVER, and AirNet the lowest NIQE.

\subsection{Temporal Consistency across Conditions}
\label{sec:supp_temporal_subsets}
\cref{tab:supp_weather_temporal_by_subset} shows competitive temporal performance across conditions, especially on snow. Compared with ViWS-Net, MoLaW achieves lower WE in all four subsets, showing that its overall WE improvement extends across degradation conditions.

\subsection{Additional Rain and Haze Comparisons}
\label{sec:supp_rain_haze}
\cref{fig:qualitative_comparison_app} presents additional comparisons on haze and rain examples. MoLaW provides competitive recovery of the fine background wallpaper patterns in the haze scene. In the rain scene, BasicVSR++ and FaverNet retain visible rain streaks. ShiftNet and ViWS-Net suppress the prominent streaks but leave localized raindrop artifacts. MoLaW further reduces these residual rain artifacts.

\subsection{Evaluation on DAVIS-test and Set8}
\label{sec:supp_davis_set8}

For this additional evaluation, we train MoLaW on the DAVIS training split for $500k$ iterations following the evaluation protocol of AverNet~\cite{zhao2024avernet} and FaverNet~\cite{zhao2026favernet}, and evaluate on DAVIS-test and Set8. As shown in \cref{tab:davis_set8}, MoLaW achieves the best SSIM in five of the six settings and ranks second in the remaining setting. Its PSNR is also competitive on DAVIS-test, ranking first at $t=6$ and second at $t=12$ and $t=24$. This evaluation adds synthetic noise, blur, and compression to clean videos. Our dataset combines these degradations with existing adverse weather or low-light conditions, requiring models to address both the original and added degradations.


\end{document}